\documentclass{article} % For LaTeX2e
\usepackage{iclr2027_conference,times}

\usepackage{amsmath,amsfonts,bm}

\def\eqref#1{equation~\ref{#1}}
\def\1{\bm{1}}

\DeclareMathAlphabet{\mathsfit}{\encodingdefault}{\sfdefault}{m}{sl}
\SetMathAlphabet{\mathsfit}{bold}{\encodingdefault}{\sfdefault}{bx}{n}

\usepackage[hidelinks,hypertexnames=false]{hyperref}
\usepackage{url}
\usepackage{graphicx}
\usepackage{booktabs}
\usepackage{multirow}
\usepackage{array}
\usepackage{colortbl}
\usepackage{makecell}
\usepackage{adjustbox}
\usepackage{algorithm}
\usepackage{algpseudocode}
\usepackage{float}
\usepackage{wrapfig}
\usepackage{caption}
\usepackage{needspace}
\usepackage{etoolbox}


\definecolor{refdarkred}{RGB}{202,54,49}
\definecolor{refciteblue}{RGB}{69,113,181}
\hypersetup{
    colorlinks=true,
    citecolor=black,
    linkcolor=black,
    urlcolor=black
}
\newcommand{\LSFigRef}[1]{%
    Fig.~\hyperref[#1]{\ref*{#1}}%
}
\newcommand{\LSTabRef}[1]{%
    Table~\hyperref[#1]{\ref*{#1}}%
}
\newcommand{\LSSecRef}[1]{%
    Sec.~\hyperref[#1]{\ref*{#1}}%
}
\newcommand{\LSAppRef}[1]{%
    \hyperref[#1]{\ref*{#1}}%
}
\newcommand{\LSAppsRef}[2]{%
    Appendices~\hyperref[#1]{\ref*{#1}}%
    and~\hyperref[#2]{\ref*{#2}}%
}

\newcommand{\LSAlgRef}[1]{%
    Algorithm~\hyperref[#1]{\ref*{#1}}%
}

\newcommand{\Enc}{E_{\theta}}
\newcommand{\Pred}{P_{\phi}}
\newcommand{\Dec}{D_{\psi}}
\newcommand{\Lsp}{\mathcal{L}_{\mathrm{sp}}}
\newcommand{\Lsa}{\mathcal{L}_{\mathrm{sa}}}
\newcommand{\Llp}{\mathcal{L}_{\mathrm{lp}}}
\newcommand{\Lla}{\mathcal{L}_{\mathrm{la}}}

\title{LS-JEPA: Learning Long Short-Term Dynamics for Fast Latent Planning}

\makeatletter
\def\@maketitle{\vbox{\hsize\textwidth
\centering
{\LARGE\sc \@title\par}\vskip 0.3in
{\bf\rule{\z@}{24pt}\@author\par}
\vskip 0.3in
}}
\makeatother

\author{%
Sihai Liu\quad Jiangliu Wang\\
Shenzhen Technology University, Shenzhen, China\\
\texttt{sihailiu379@outlook.com}\quad\texttt{wangjiangliu@sztu.edu.cn}
}

\begin{document}

\iclrfinalcopy
\maketitle
% arXiv/release version: override the template's conference-review header.
\lhead{Preprint}
\vspace{-0.30in}

\begin{abstract}
Joint-Embedding Predictive Architecture (JEPA) offers a promising route to model-based control by predicting future latent dynamics. 
Current approaches mainly adopt one-step prediction objectives, which fail to capture the long-term latent transitions for action recovery. 
In this work, we introduce LS-JEPA, an end-to-end latent world model that jointly learns forward and inverse dynamics across Long Short-term temporal scales. Specifically, LS-JEPA combines one-step prediction with fixed-horizon autoregressive rollout, while an endpoint-conditioned action decoder reconstructs both individual actions and multi-step action sequences from latent displacements. These complementary objectives encourage predictive, action-relevant representations and directly connect latent transitions to control. 
Furthermore, the learned one-step and multi-step inverse mappings can be naturally used for fast latent planning during the inference time. We propose a Test-Time Replanning (TTR) strategy in which a goal-directed action sequence is decoded and then a one-step correction from a fresh observation is applied to refine the action. 
Extensive experiments are conducted to validate our proposed approach. The results show that LS-JEPA achieves the state-of-the-art results with 96.00\%, 100.00\%, 99.67\%, and 100.00\% on Push-T, OGBench-Cube, Reacher, and Two-Room, respectively, yielding a macro-average of 98.92\% with only 11\,ms of planning time per decision. These results suggest that jointly learning Long Short-Term forward and inverse dynamics with our proposed TTR strategy enjoys both the accuracy and efficiency for latent planning.

Project is available at \url{https://github.com/danmo497/LS-JEPA}.
\end{abstract}

\section{Introduction}

World models provide a framework for planning and control by learning how an environment evolves under actions. Early approaches coupled latent dynamics with observation reconstruction~\citep{ha2018worldmodels,hafner2019planet,hafner2020dreamer}, whereas more recent methods increasingly model dynamics directly in representation space, thereby avoiding the need to reproduce task-irrelevant visual detail~\citep{hansen2024tdmpc2,zhou2025dinowm}. 
World models of Joint-Embedding Predictive Architecture (JEPA)~\citep{lecun2022path} style extend this principle by learning predictive representations without reconstructing observations: an encoder maps observations to latent states, and an action-conditioned predictor models their evolution by predicting future representations rather than future pixels. This shifts the objective from reproducing appearance towards capturing the aspects of the environment that are most relevant to dynamics and control. Within this paradigm, DINO-WM~\citep{zhou2025dinowm} models dynamics over pretrained visual features, LeWorldModel (LeWM)~\citep{maes2026lewm} enables stable end-to-end learning of representations and latent dynamics, and Delta-JEPA~\citep{zhang2026deltajepa} introduces inverse-dynamics supervision to retain action-relevant information in latent transitions.

Yet three limitations remain. First, learning control-relevant representations from dynamics alone is challenging to optimize. Since the learned latent space is ultimately used for planning, it is desirable to shape the representation through action-conditioned transitions rather than through generic statistical regularizers that are not explicitly tied to controllable dynamics. However, local dynamics supervision alone leaves substantial freedom in how the latent space is organized.
%\noindent \LSTabRef{tab:long_objective_ablation} tests this choice: the full objective reaches $90.17\%$ macro Pure-CEM success after 10 epochs, outperforming either long-term objective alone. 
Second, planning requires repeated prediction beyond local transitions, allowing small errors to accumulate and distort imagined futures. Third, forward prediction need not expose the inverse mapping from transitions to actions. Action selection is then left to test-time optimization, where planners such as the cross-entropy method (CEM) repeatedly sample and evaluate candidate sequences.

\begin{wrapfigure}{r}{0.46\textwidth}
    \centering
    \vspace{-6pt}
    \includegraphics[width=0.44\textwidth]{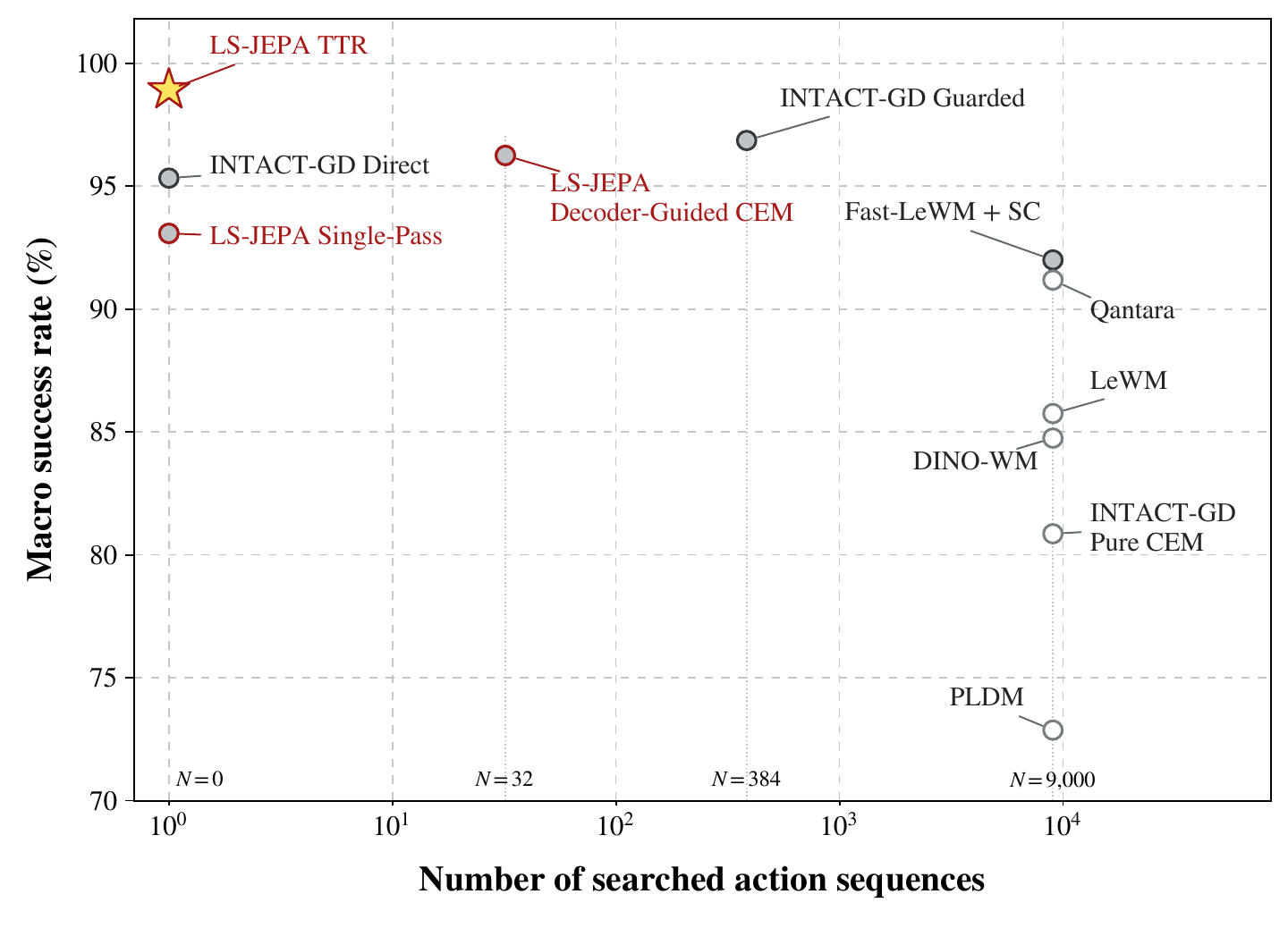}
    \caption{
    Comparison of performance and the number of searched sequences between LS-JEPA and other methods.
    Macro-average success is plotted against worst-task success across the four benchmark environments. Numbers in brackets denote the deployment search budget, measured as the number of sampled action sequences. The upper-right region therefore corresponds to methods with high average and worst-task success on the evaluated tasks. LS-JEPA variants expose the effect of different deployment strategies, with TTR attaining the strongest overall trade-off while using zero candidate-sequence sampling.
    }
    \label{fig:teaser}
\end{wrapfigure}

To tackle these problems, we introduce LS-JEPA, an end-to-end latent world model designed to learn forward and inverse dynamics across Long and Short-Term temporal scales. LS-JEPA constrains forward dynamics through both one-step prediction and fixed-horizon autoregressive rollout, requiring the same predictor to remain consistent under recursive application. In parallel, a long short-term action decoder (LSAD) recovers both one-step and multi-step action sequences from latent endpoint transitions. Forward and inverse supervision therefore act on complementary aspects of the same latent dynamics: the former promotes temporally consistent prediction, whereas the latter encourages transitions to retain action information associated with state change. The resulting representation is intended not only to predict future latent states, but also to make the actions underlying those transitions directly recoverable.

This joint formulation changes the role of the world model at test time. Rather than relying on increasingly expensive search to compensate for imperfect latent dynamics, LS-JEPA shifts more of the computational burden into representation learning itself. Across Two-Room, Push-T, Reacher and OGBench-Cube, LS-JEPA exhibits markedly smaller raw model-space rollout drift and slower one-step-normalized relative error accumulation than LeWM, while supporting accurate control with markedly reduced search. Combined with lightweight Test-Time Replanning (TTR), it achieves a 98.92\% macro-average success rate with zero candidate-sequence sampling and only 11\,ms of planning time per decision in the no-rendering setting. Under the matched 25-step goal-offset protocol, these results demonstrate effective control without candidate-sequence sampling as shown in \LSFigRef{fig:teaser}. The rollout diagnostics show smaller native latent drift and slower one-step-normalized relative error growth, not representation-independent gains in physical prediction accuracy. 

Our contributions are threefold: (1) We propose LS-JEPA, which jointly learns long- and short-term forward prediction and inverse action recovery for better latent representation learning and planning. (2) We propose a strategy of TTR, combining goal-directed sequence decoding with one observation-based correction, which improves the efficiency of inference by avoiding candidate-sequence sampling. (3) We achieve state-of-the-art performances on four environments with accuracy of 96.00\%, 100.00\%, 99.67\%, and 100.00\% on Push-T, OGBench-Cube, Reacher, and Two-Room, and a 98.92\% macro success at 11\,ms per decision with TTR.

% \begin{itemize}
%     \item We introduce LS-JEPA, a multi-timescale bidirectional latent world model that jointly constrains local and long-horizon forward and inverse dynamics, enabling effective learning of predictive and action-relevant representations within 10 training epochs.

%     \item We combine multi-timescale forward supervision with LSAD to constrain recursive latent prediction while supervising direct action recovery from endpoint transitions.

%     \item We show across four control environments that these learned dynamics exhibit smaller native latent drift and slower one-step-normalized relative error growth, while supporting control under the matched goal-offset protocol and reaching 98.92\% macro success with zero candidate-sequence sampling and 11\,ms of planning time per decision.
% \end{itemize}

\section{Related Work}

\subsection{World Models}

World Models~\citep{ha2018worldmodels}, PlaNet~\citep{hafner2019planet}, and Dreamer~\citep{hafner2020dreamer} learn latent dynamics with an observation model; DreamerV3~\citep{hafner2023dreamerv3} and DayDreamer~\citep{wu2022daydreamer} extend this approach across control tasks. TD-MPC~\citep{hansen2022tdmpc} and TD-MPC2~\citep{hansen2024tdmpc2} remove observation reconstruction but retain reward and value supervision. Among reconstruction-free approaches, DINO-WM~\citep{zhou2025dinowm} predicts frozen visual features, while PLDM~\citep{sobal2025pldm} studies reward-free offline planning. LeWM~\citep{maes2026lewm} jointly learns representations and dynamics, while Sub-JEPA~\citep{zhao2026subjepa} adds subspace regularization. LS-JEPA couples this latent modeling approach with forward and inverse supervision at two temporal scales.

% \subsection{Action-Sensitive and Multi-Timescale Latent Dynamics}

% Learning to predict future representations does not ensure that those representations distinguish the effects of different actions. CLOUD~\citep{wang2021cloud} couples forward and inverse dynamics to learn representations that retain information relevant to interaction. In latent world models, Delta-JEPA~\citep{zhang2026deltajepa} and Sensorimotor World Models (SMWM)~\citep{ivashkov2026smwm} use inverse-dynamics supervision to retain action information in latent transitions. World-Action Model (WAM)~\citep{han2026wam} also uses inverse dynamics to regularize representations. World Models as Group Actions~\citep{wang2026groupactions} takes a different approach, constraining how actions correspond to transformations in latent space. A related question is how to retain action information in both short-term and long-term predictions. PSG-JEPA~\citep{yan2026psgjepa} grounds latent states in proprioception and uses physical-state changes over different time intervals to supervise latent transitions. ActSWM~\citep{gan2026actswm} likewise encourages action sensitivity over multi-step rollouts. These works are closely related to our interest in action-sensitive representations and long-term prediction. LS-JEPA jointly learns long and short-term forward and inverse dynamics. Forward prediction and inverse action recovery are supervised in both cases, with the aim of retaining action information during recursive rollout.

\subsection{Action-Sensitive and Multi-Timescale Latent Dynamics}
Learning to predict future representations does not ensure that those representations distinguish the effects of different actions. CLOUD~\citep{wang2021cloud} couples forward and inverse dynamics to learn representations that retain information relevant to interaction. Sensorimotor World Models (SMWM)~\citep{ivashkov2026smwm} and World-Action Model (WAM)~\citep{han2026wam} use inverse dynamics to preserve action information in latent transitions. World Models as Group Actions~\citep{wang2026groupactions} takes a different approach, constraining how actions correspond to transformations in latent space. A related question is how to retain action information in both short-term and long-term predictions. PSG-JEPA~\citep{yan2026psgjepa} grounds latent states in proprioception and uses physical-state changes over different time intervals to supervise latent transitions. ActSWM~\citep{gan2026actswm} likewise encourages action sensitivity over multi-step rollouts. 

Three prior works are particularly relevant to LS-JEPA: Delta-JEPA~\citep{zhang2026deltajepa}, V-JEPA~2-AC~\citep{assran2025vjepa2}, and HWM~\citep{zhang2026hwm}.
Delta-JEPA~\citep{zhang2026deltajepa} recovers actions from adjacent latent states without multi-step or long-horizon training.
V-JEPA~2-AC~\citep{assran2025vjepa2} trains its predictor with a two-step rollout loss in practical settings.
HWM~\citep{zhang2026hwm} guides planning with intermediate latent subgoals.
In contrast, LS-JEPA jointly learns multi-step forward rollouts and inverse dynamics at two time scales, using one decoder to recover action chunks and longer sequences from latent displacements. The same action decoder is directly used to generate future action sequences during execution, while TTR further refines the final action chunk based on updated observations.
% Three works are particularly relevant to LS-JEPA, including Delta-JEPA~\citep{zhang2026deltajepa}, V-JEPA~2-AC~\citep{assran2025vjepa2}, and HWM~\citep{zhang2026hwm}.
% Delta-JEPA~\citep{zhang2026deltajepa} recovers actions from adjacent latent states without modeling a multi-step long-horizon training.
% V-JEPA~2-AC~\citep{assran2025vjepa2} trains its predictor with a two-step rollout loss in practice. 
% HWM~\citep{zhang2026hwm} guides planning with intermediate latent subgoals. 
% LS-JEPA jointly learns multi-step forward rollouts and inverse dynamics at two timescales, using one decoder to recover action blocks and longer sequences from latent displacements. The same action decoder is directly employed to generate future action sequences during execution, while TTR further refines the final action chunk based on updated observations.

\subsection{Search-Efficient Control with Latent World Models}

Planning with a latent world model often requires evaluating many candidate action sequences at test time. A common choice is the Cross-Entropy Method (CEM)~\citep{rubinstein1999cross}, with iCEM~\citep{pinneri2021icem} improving sampling efficiency. Other approaches use model structure to guide the search, including hierarchical latent planning~\citep{zhang2026hwm} and inverse-dynamics-based trajectory evaluation~\citep{seo2026acid}. Several recent methods seek to reduce the need for online search. Latent Geometry Beyond Search~\citep{nguyen2026latentgeometry} amortizes planning through goal-conditioned inverse dynamics. TD-JEPA~\citep{bai2026tdjepa} learns a latent geometry informed by temporal distance, while INTACT~\citep{sun2026intact} maps latent goal displacement directly to actions. In LS-JEPA, long and short-term inverse dynamics are learned alongside the corresponding forward dynamics, allowing actions to be decoded directly from latent transitions. We use this action decoding to reduce reliance on sampling-based planning at test time.

\section{Method}
\label{sec:method}

\subsection{Overview}
\begin{figure}[!htbp]
\centering
\includegraphics[width=0.95\linewidth]{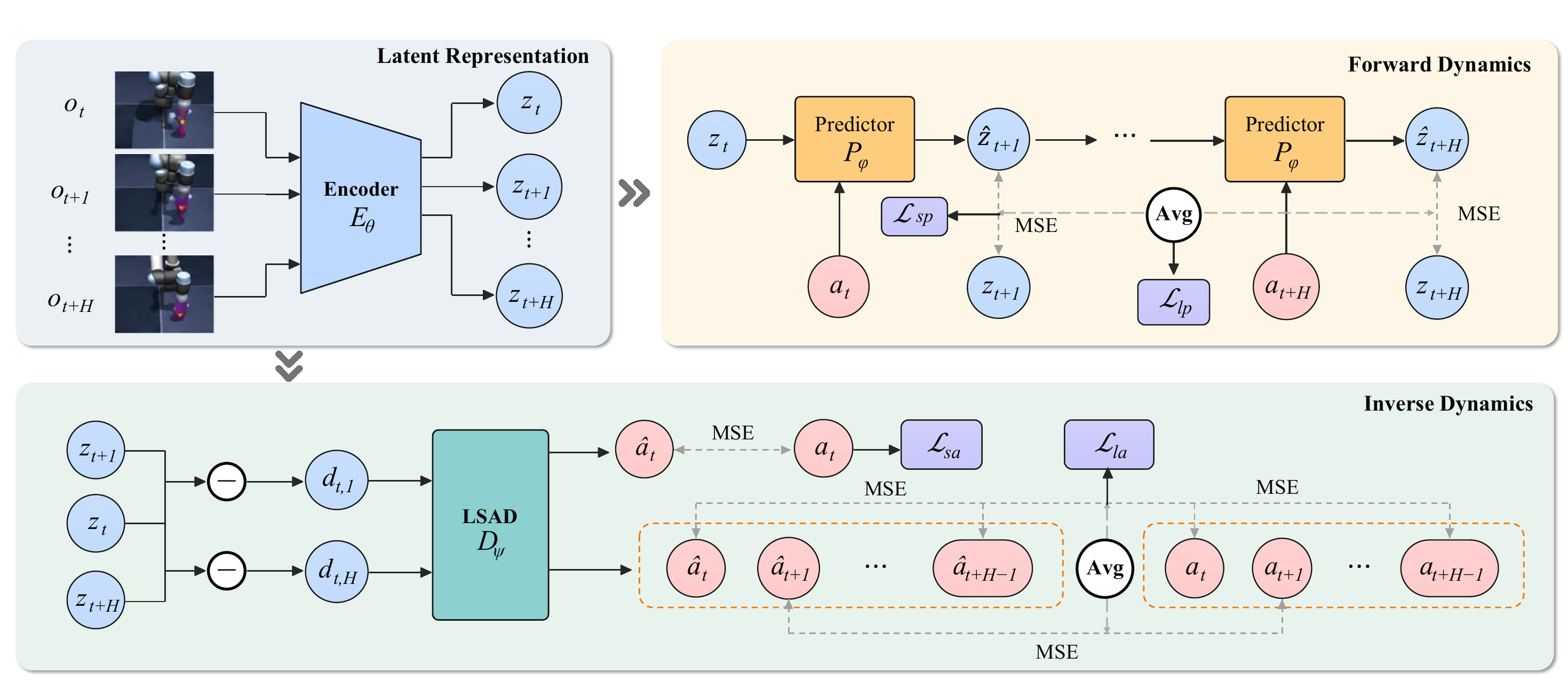}
\caption{Overview of LS-JEPA.
A shared encoder maps observations to latent states (top left), and the
forward predictor rolls these states forward under recorded actions (top right).
Given the displacement $z_{t+h}-z_t$ and horizon $h\in\{1,H\}$, LSAD
recovers a single action block or the intervening sequence of blocks (bottom).}
\label{fig:overview}
\end{figure}

Given offline trajectories of RGB observations $o_t$ and continuous actions $a_t$, we propose LS-JEPA, which learns both long and short-term forward and inverse dynamics as shown in \LSFigRef{fig:overview}.
Our goal is to learn latent transitions that support both prediction and action recovery.
A shared encoder maps observations to latent states $z_t=\Enc(o_t)$.
An action-conditioned predictor $\Pred$ predicts subsequent latent states, while a long short-term action decoder (LSAD) $\Dec$ recovers actions from the displacement between two encoded observations.
We train both mappings over one step and a longer horizon, sharing their parameters across the two scales. At inference time, LSAD decodes a sequence from the current-to-goal latent displacement. Its one-step mapping can update the final action from a fresh observation.

\subsection{Training Forward and Inverse Dynamics}

Given latent states $z_t$ extracted from Encoder $\Enc$, we then train forward and inverse dynamics, i.e., forward latent prediction and inverse action recovery at Long and Short-Term temporal scales, including a single transition and a horizon of $H$ steps.

\paragraph{Forward dynamics.}
We train the action-conditioned predictor using both single-step
and multi-step supervision.
Starting from the encoded observation $\hat z_t=z_t$,
the predictor recursively generates future latent states:
\begin{equation}
\hat z_{t+h}
=
\Pred(\hat z_{t+h-1},a_{t+h-1}),
\qquad h=1,\ldots,H.
\label{eq:forward_rollout}
\end{equation}
The first prediction uses the encoded state $z_t$;
subsequent predictions use the preceding model output.
Recorded actions are provided throughout the rollout.

For the first transition, we minimize the mean squared error
between the predicted state $\hat z_{t+1}$ and the encoded
observation $z_{t+1}$:
\begin{equation}
\Lsp
=
\frac{1}{D}
\left\|\hat z_{t+1}-z_{t+1}\right\|_2^2,
\label{eq:short_loss}
\end{equation}
where $D$ is the latent dimension.
This objective directly supervises local transition accuracy.

To also supervise predictions made from the model's own outputs,
we average the latent prediction error over the full rollout:
\begin{equation}
\Llp
=
\frac{1}{HD}\sum_{h=1}^{H}
\left\|\hat z_{t+h}-z_{t+h}\right\|_2^2.
\label{eq:long_loss}
\end{equation}
The two objectives therefore emphasize local accuracy and
accuracy across recursive predictions, respectively.
Although $\Llp$ includes the first step, the separate $\Lsp$
term provides additional control over its weight.
Cross-encoder comparisons of these representation-dependent
errors are discussed in \LSAppRef{app:rollout_comparability}.

\paragraph{Inverse dynamics.}
We complement forward prediction with action recovery,
encouraging latent transitions to preserve information about
the actions connecting their endpoints.
Given two encoded observations separated by $h$ steps,
LSAD predicts the intervening actions from their displacement:
\begin{equation}
d_{t,h}=z_{t+h}-z_t,\qquad
\hat{\mathbf a}_{t:t+h-1}^{(h)}=\Dec(d_{t,h},h),
\quad h\in\{1,H\}.
\label{eq:inverse_mapping}
\end{equation}
The decoder uses shared action queries to attend to the transition
representation, with a horizon embedding distinguishing the two scales.
It receives no intermediate states, consistent with the
current--goal input available at deployment.

At the single-step scale, LSAD predicts the action connecting
consecutive states, supervised by
\begin{equation}
\Lsa = \|\hat a_t^{(1)}-a_t\|_2^2.
\label{eq:short_inverse_loss}
\end{equation}
At the long-term scale, the same decoder predicts $H$ actions
from the endpoint displacement $d_{t,H}$.
We compare each prediction with the recorded action at the
corresponding position:
\begin{equation}
\Lla = \frac{1}{H}\sum_{k=0}^{H-1}
\|\hat a_{t+k}^{(H)}-a_{t+k}\|_2^2.
\label{eq:long_inverse_loss}
\end{equation}
Together, these losses supervise action recovery from both local
and long-horizon displacements.
Since different action sequences can connect the same endpoints,
the recorded sequence provides a training target rather than
a unique inverse solution.

%\subsection{Training Objective and Optimization}
We jointly train the encoder, predictor and LSAD with the weighted objective as follows:
\begin{equation}
\mathcal{L}
=
\underbrace{
\lambda_{\mathrm{sp}}\mathcal{L}_{\mathrm{sp}}
+
\lambda_{\mathrm{lp}}\mathcal{L}_{\mathrm{lp}}
}_{\substack{\text{Long Short-Term}\\\text{Forward Dynamics}}}
+
\underbrace{
\lambda_{\mathrm{sa}}\mathcal{L}_{\mathrm{sa}}
+
\lambda_{\mathrm{la}}\mathcal{L}_{\mathrm{la}}
}_{\substack{\text{Long Short-Term}\\\text{Inverse Dynamics}}}.
\end{equation}
Training begins with the two local objectives, followed by the long-term losses.
When long-term action recovery is first introduced, we detach its input displacement from the encoder, then enable that gradient path in the next stage.
The local objectives remain active throughout this schedule.
\LSAppRef{app:implementation_details} gives the architecture, loss weights and complete training procedure.

% Main text
\subsection{Inference Strategies}
At inference time, we consider two search-based strategies,
Pure CEM~\citep{maes2026lewm} and Decoder-Guided CEM,
and three strategies without candidate sampling,
Single-Pass, One-Step Refinement, and Test-Time Replanning (TTR).
We describe the latter three below and provide the search-based
alternatives in \LSAppRef{app:search_inference}.
Given an initial observation $o_1$ and a goal observation $o_g$,
we encode them as $z_1=\Enc(o_1)$ and $z_g=\Enc(o_g)$.
The planning horizon comprises $H$ action blocks, indexed
from $1$ to $H$.

\paragraph{Single-Pass.}
We use the goal representation as the target endpoint and decode
an initial action sequence from the current-to-goal displacement:
\begin{equation}
\hat{\mathbf a}_{1:H}=\Dec(z_g-z_1,H).
\label{eq:direct_decoding}
\end{equation}
Single-Pass executes this sequence open-loop.
It requires one encoding pass for each endpoint and one decoding
pass, without candidate sampling or forward-model rollout.
The predictor is used during training but is not called
during Single-Pass inference.

\paragraph{One-Step Refinement.}
We train the action decoder on horizons of
$H\in\{1,2,3,4,5\}$ action blocks. At block $h$ of an $H$-block plan,
we encode the current observation as $z_h=\Enc(o_h)$ and decode the
remaining $H-h+1$ blocks from the displacement to the goal $z_g$:
{\color{black}
\begin{equation}
(\hat a_{h\mid h},\ldots,\hat a_{H\mid h})
  = \Dec(z_g-z_h,H-h+1),
\qquad
a_h^{\mathrm{exec}}=\hat a_{h\mid h}.
\end{equation}}
We execute only the first block of this sequence.
If blocks remain, we observe $o_{h+1}$ and replan from the new state.

\paragraph{Decoder-Guided One-Step Refinement.}
At block $h$, the decoder proposes a plan for the
remaining $k=H-h+1$ blocks. We use this plan to initialize CEM, which
samples 16 candidate sequences per iteration for two iterations.
Let $\mathcal{C}_h$ denote the sampled sequences and
$\operatorname{Rollout}_{\Pred}(z_h,\mathbf{a})$ the terminal latent
state predicted from $z_h$ under sequence $\mathbf{a}$.
\begin{equation}
\begin{aligned}
\hat{\mathbf{a}}_{h:H} &= \Dec(z_g-z_h,k),\\
\mathbf{a}^{*}_{h:H}
&= \arg\min_{\mathbf{a}\in\mathcal{C}_h}
   d_z\!\left(\operatorname{Rollout}_{\Pred}(z_h,\mathbf{a}),z_g\right),\\
a_h^{\mathrm{exec}} &= \mathbf{a}^{*}_{h:H}[1].
\end{aligned}
\end{equation}
We execute the first block of the selected sequence,
observe $o_{h+1}$, and repeat the search if blocks remain.

\paragraph{Test-Time Replanning (TTR).}
TTR executes the first $H-1$ blocks of the initial sequence
unchanged and uses observation feedback only for the final block.
After observing $o_H$, we replace the final planned action with
\begin{equation}
a_H^{\mathrm{exec}}
=
\Dec\!\left(z_g-\Enc(o_H),1\right).
\label{eq:ttr_correction}
\end{equation}
This correction preserves the $H$-block execution horizon
and adds one encoding and decoding pass relative to Single-Pass.
It requires no forward-model rollout, candidate sampling,
or parameter updates in \LSAppRef{app:ttr_algorithm}.

\raggedbottom
\section{Experiments}

In this section, we first compare our proposed LS-JEPA with existing methods on four visual control tasks: Push-T, Cube, Reacher, and Two-Room. We then conduct experiments to validate the effectiveness of long-term training objectives and different inference strategies. We finally analyze the robustness of LeWM and our method from different perspectives in details. 

\subsection{Experimental Setup}
We evaluate offline RGB-to-action control on Push-T, OGBench-Cube,
Reacher, and Two-Room using the LeWorldModel benchmark.
Each goal is an observation sampled 25 simulator steps after the
initial state, corresponding to $H=5$ with five simulator steps
per action block.
We use the benchmark success criterion for each task.
Models are trained separately from scratch for 10 epochs, without
rewards, goal labels, or online interaction.
For LS-JEPA, we use three random seeds $\{0,1,42\}$ and evaluate
100 episodes per seed.
Encoder, optimizer, compute, and objective-schedule details are
given in \LSAppRef{app:implementation_details}.

\subsection{Comparison with State-of-the-Art Results}
\label{sec:inference_efficiency}

\begin{figure}[!ht]
    \centering
    \includegraphics[width=0.95\linewidth]{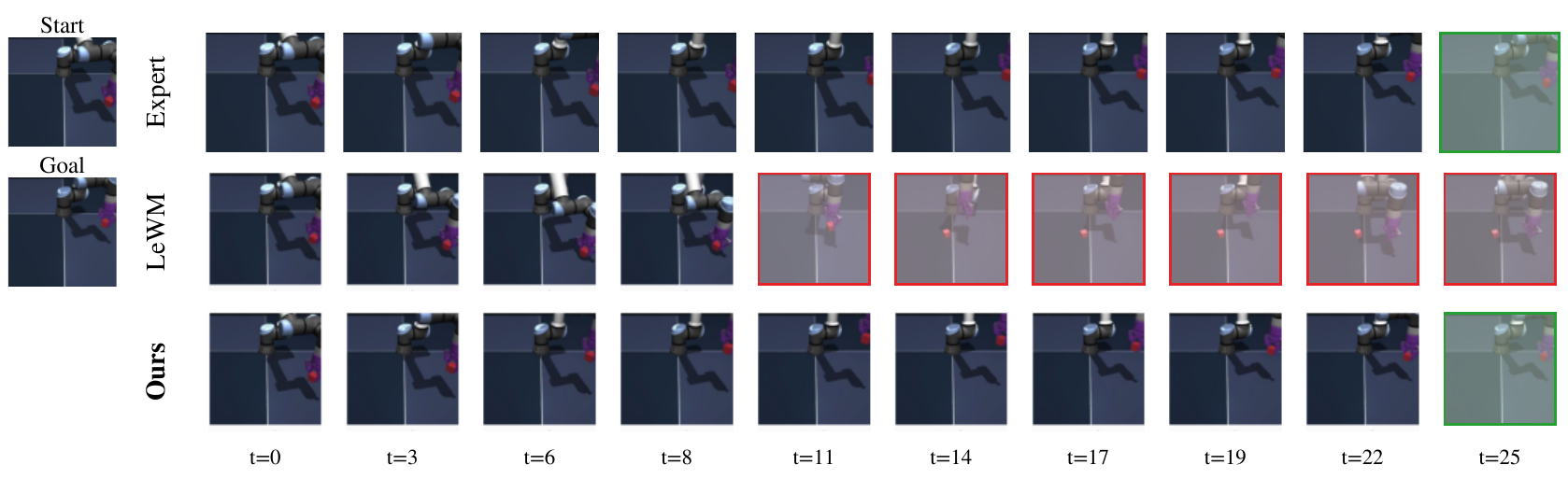}
    \caption{Visualization of OGBench-Cube trajectories of LeWM and our LS-JEPA. Green frames mark the successful endpoints and red frames mark the failure cases.}
    \label{fig:sota_tradeoff}
\end{figure}

We compare our method with other methods as shown in \LSTabRef{tab:main_comparison}. 
It can be seen that LS-JEPA with TTR achieves the state-of-the-art results on four individual environments.
It  achieves $96.00\%$ on Push-T, $100.00\%$ on Cube,
$99.67\%$ on Reacher, and $100.00\%$ on Two-Room.
Averaged over three training seeds, its macro success is
$98.92\pm0.76\%$, exceeding the strongest listed INTACT variant
($96.86\pm0.38\%$) by $2.06$ percentage points.
TTR uses no sampled candidate action sequences, whereas that
INTACT variant uses 384.
Within LS-JEPA, TTR improves macro success over single-pass
decoding ($93.08\%$) and decoder-guided CEM ($96.25\%$)
by $5.84$ and $2.67$ percentage points, respectively.
The matched-start example in \LSFigRef{fig:sota_tradeoff}
illustrates the corresponding behavioral difference:
LS-JEPA with TTR reaches the goal, whereas LeWM with CEM
diverges from the matched starting state.
This example complements the aggregate success rates;
further trajectories are provided in
\LSAppRef{app:matched_trajectories}.

\begin{table*}[t]
\centering
\scriptsize
\setlength{\tabcolsep}{2.4pt}
\renewcommand{\arraystretch}{1.05}

\caption{Comparison with other methods on Push-T, Cube, Reacher and
Two-Room environments~\citep{maes2026lewm}. Prior results are taken
from INTACT and Delta-JEPA. LS-JEPA follows the matched task protocol.
We report mean $\pm$ sample standard deviation over three training
seeds $\{0,1,42\}$, with 100 episodes per seed. Seq. denotes the number
of sampled candidate sequences, while Macro is the mean success rate
across the four tasks.}
\label{tab:main_comparison}

\begin{adjustbox}{max width=0.95\linewidth,center}
\begin{tabular}{llcrrrrr}
\toprule
Method / objective & Deployment & Seq.
& Push-T & Cube & Reacher & Two-Room & Macro \\
\midrule

DINO-WM \citep{zhou2025dinowm}
& CEM (published) & 9k
& $74.0\!\pm\!4.5$ & $86.0\!\pm\!4.7$
& $79.0\!\pm\!5.1$ & $100.0\!\pm\!.0$ & 84.75 \\

LeWM \citep{maes2026lewm}
& CEM $300{\times}(30/10)$ & 9k/3k
& $96.0\!\pm\!4.0$ & $74.0\!\pm\!3.0$
& $86.0\!\pm\!5.0$ & $87.0\!\pm\!2.5$ & 85.75 \\

Fast-LeWM \citep{gao2026fastlewm}
& matched CEM & 9k
& 96.0 & 80.0 & 88.0 & 98.0 & 90.50 \\

Fast-LeWM + SC \citep{gao2026fastlewm}
& CEM + score & 9k
& 98.0 & 82.0 & 90.0 & 98.0 & 92.00 \\

Qantara \citep{rakhimov2026qantara}
& CEM $300{\times}30$, $K=4$ & 9k
& $90.1\!\pm\!1.1$ & $93.7\!\pm\!.7$
& $80.9\!\pm\!1.8$ & $100.0\!\pm\!.0$ & 91.18 \\

PLDM \citep{sobal2025pldm}
& Pure CEM $300{\times}30$ & 9k
& $76.13\!\pm\!1.70$ & $57.27\!\pm\!1.53$
& $64.33\!\pm\!2.14$ & $93.73\!\pm\!1.03$ & 72.87 \\

Sub-JEPA \citep{zhao2026subjepa}
& Pure CEM $300{\times}30$ & 9k
& $63.73\!\pm\!.12$ & $62.67\!\pm\!1.45$
& $81.00\!\pm\!2.40$ & $90.60\!\pm\!.53$ & 74.50 \\

Delta-JEPA \citep{zhang2026deltajepa}
& Pure CEM $300{\times}30$ & 9k
& $89.07\!\pm\!1.90$ & $79.27\!\pm\!1.81$
& $81.33\!\pm\!.50$ & $100.00\!\pm\!.00$ & 87.42 \\

GC-IDM \citep{nguyen2026latentgeometry}
& Direct & 0
& $84.7\!\pm\!5.0$ & $99.3\!\pm\!1.2$
& $100.0\!\pm\!.0$ & $100.0\!\pm\!.0$ & 96.00 \\

PRISM \citep{wang2026prism}
& MPPI $128{\times}30$ & 3,840
& $89\!\pm\!4$ & $79\!\pm\!6$ & -- & -- & -- \\

C-JEPA \citep{nam2026cjepa}
& CEM $300{\times}30$ & 9k
& 88.67 & -- & -- & -- & -- \\

GC-IDM \citep{nguyen2026latentgeometry}
& Direct & 0
& $9.33\!\pm\!2.31$ & $69.33\!\pm\!7.02$
& $84.33\!\pm\!2.08$ & $99.33\!\pm\!.58$ & 65.58 \\

PRISM \citep{wang2026prism}
& PoG-MPPI $128{\times}30$ & 3,840
& $18.67\!\pm\!5.51$ & $86.67\!\pm\!1.15$
& $66.33\!\pm\!1.15$ & $88.33\!\pm\!1.53$ & 65.00 \\

\addlinespace[1pt]
\multirow{4}{*}{INTACT, goal displacement \citep{sun2026intact}}
& Direct & 0
& $85.78\!\pm\!1.54$ & $100.00\!\pm\!.00$
& $97.67\!\pm\!.00$ & $97.89\!\pm\!1.26$ & $95.33\!\pm\!.58$ \\

& Pure CEM $300{\times}30$ & 9k
& $88.44\!\pm\!1.17$ & $68.44\!\pm\!.77$
& $83.67\!\pm\!.67$ & $82.89\!\pm\!.84$ & $80.86\!\pm\!.51$ \\

& Actor-on CEM $300{\times}30$ & 9k
& $93.56\!\pm\!.96$ & $96.89\!\pm\!.19$
& $86.67\!\pm\!.88$ & $98.00\!\pm\!1.15$ & $93.78\!\pm\!.77$ \\

& Guarded A $128{\times}3$ & 384
& $92.22\!\pm\!.69$ & $99.78\!\pm\!.19$
& $97.44\!\pm\!.77$ & $98.00\!\pm\!1.15$ & $96.86\!\pm\!.38$ \\

\midrule
\multirow{6}{*}{LS-JEPA (Ours)}
& Single-Pass & 0
& $92.33\!\pm\!3.21$ & $100.00\!\pm\!.00$
& $80.00\!\pm\!5.29$ & $100.00\!\pm\!.00$
& $93.08\!\pm\!1.88$ \\

& Pure CEM $300{\times}30$ & 9k
& $94.00\!\pm\!2.00$ & $80.67\!\pm\!3.06$
& $86.00\!\pm\!6.00$ & $100.00\!\pm\!.00$
& $90.17\!\pm\!.58$ \\

& One-Step Refinement
& 0
& $95.00\!\pm\!1.00$
& $100.00\!\pm\!.00$
& $99.67\!\pm\!.58$
& $100.00\!\pm\!.00$
& $98.67\!\pm\!.14$ \\

& Decoder-Guided CEM $16{\times}2$ & 32
& $94.33\!\pm\!2.31$ & $100.00\!\pm\!.00$
& $90.67\!\pm\!3.06$ & $100.00\!\pm\!.00$
& $96.25\!\pm\!.50$ \\

& TTR & 0
& $96.00\!\pm\!3.00$ & $100.00\!\pm\!.00$
& $99.67\!\pm\!.58$ & $100.00\!\pm\!.00$
& $98.92\!\pm\!.76$ \\

& Decoder-Guided One-Step Refinement
& 32 % Candidate count not supplied.
& $\mathbf{99.00\!\pm\!1.00}$
& $\mathbf{100.00\!\pm\!.00}$
& $\mathbf{100.00\!\pm\!.00}$
& $\mathbf{100.00\!\pm\!.00}$
& $\mathbf{99.75\!\pm\!.25}$ \\

\bottomrule
\end{tabular}
\end{adjustbox}
\end{table*}

\paragraph{Planning cost.}
\begin{wraptable}{r}{0.40\textwidth}
    \centering
    \vspace{-12pt}
    \caption{Latent planning latency (ms) of different inference methods.}
    \label{tab:planning_efficiency}

    \footnotesize
    \renewcommand{\arraystretch}{0.95}
    \begin{tabular}{@{}p{0.62\linewidth}@{\hspace{0.6em}}r@{}}
        \toprule
        Method & Time \\
        \midrule
        \multicolumn{2}{@{}l}{\textit{INTACT}} \\
        Guarded A ($128 \times 3$) & 148.5 \\
        Direct & 22.5 \\
        \midrule
        \multicolumn{2}{@{}l}{\textit{LS-JEPA (Ours)}} \\
        Decoder-Guided One-Step Refinement
            & 139 \\
        One-Step Refinement
            & 31 \\
        Decoder-Guided CEM ($16 \times 2$) & 25 \\
        TTR & 11 \\
        \textbf{Single-Pass} & \textbf{6} \\
        \bottomrule
    \end{tabular}
\end{wraptable}
\LSTabRef{tab:planning_efficiency} shows that LS-JEPA supports efficient
planning. Single-Pass takes only $6$ ms per decision, compared with $22.5$ ms
for INTACT Direct and $148.5$ ms for INTACT Guarded A. TTR takes $11$ ms
while improving macro success from $93.08\%$ to $98.92\%$, and remains
cheaper than Decoder-Guided CEM. Thus, feedback improves success
with modest additional planning cost and no extensive candidate sampling.

% \begin{figure}[!htbp]
%     \centering
%     \includegraphics[width=0.72\linewidth]{figures/planning_efficiency.pdf}
%     \caption{\textbf{Planning time per decision.} Direct, TTR, Decoder-Guided CEM, and Pure CEM require $6$, $11$, $25$, and $730$ ms, respectively. The horizontal axis is logarithmic.}
%     \label{fig:planning_efficiency}
% \end{figure}

\subsection{Ablation Studies}

\paragraph{Effectiveness of long-term objectives.}
\LSTabRef{tab:long_objective_ablation} shows the effectiveness of long-term forward and inverse objectives. Under Pure CEM, the short-term-only baseline reaches $83.25\%$ macro success. Adding long-term forward supervision raises this to $86.83\%$, and adding long-term inverse supervision gives $86.92\%$. Using both reaches $90.17\%$, a gain of $6.92$ percentage points under the same inference strategy. The benefit depends on how the model is deployed. Adding the long-term forward objective to inverse supervision lowers Single-Pass macro success from $95.25\%$ to $93.08\%$, but raises TTR success from $96.50\%$ to $98.92\%$. 
%The joint objective therefore helps Pure CEM and TTR without improving every inference strategy. 
Additional representation diagnostics are provided in \LSAppRef{app:spectral_geometry}.

\paragraph{Forward and inverse dynamics ablation.}
To assess how forward and inverse dynamics supervision
contribute to goal-reaching, we compare models trained with forward
dynamics alone, inverse dynamics alone, or both objectives, as shown in \LSTabRef{tab:fd_id_ablation}.
The inverse objective requires the decoder to recover
actions from latent transitions, encouraging the encoder to preserve
action information. Forward prediction provides additional supervision:
adding it to inverse dynamics improves TTR success on Push-T, Reacher,
and Two-Room, while Cube remains at $100\%$.

\begin{table}[!htbp]
\centering
\caption{
Effectiveness of long-term forward and inverse objectives. Checkmarks and crosses indicate whether each long-term objective is used during training. The short-term objectives $\mathcal{L}_{sp}$ and $\mathcal{L}_{sa}$ are active in every configuration and are omitted from the table. The first row is the baseline. Other rows report success rates (\%) and differences from this baseline in percentage points. Without $\mathcal{L}_{la}$, the decoder conditioned on the sequence endpoints is not trained, so these models are evaluated only with Pure CEM.
}
\label{tab:long_objective_ablation}
\scriptsize
\setlength{\tabcolsep}{4.2pt}
\renewcommand{\arraystretch}{1.05}
\begin{adjustbox}{max width=0.98\textwidth,center}
\begin{tabular}{cclrrrrr}
\toprule
\multicolumn{2}{c}{\textbf{Long-term objectives}}
& \multirow{2}{*}{\textbf{Deployment}}
& \multirow{2}{*}{\textbf{PushT}}
& \multirow{2}{*}{\textbf{Cube}}
& \multirow{2}{*}{\textbf{Reacher}}
& \multirow{2}{*}{\textbf{TwoRoom}}
& \multirow{2}{*}{\textbf{Macro}} \\
\cmidrule(lr){1-2}
$\mathcal{L}_{lp}$
& $\mathcal{L}_{la}$
& & & & & & \\

\midrule

% ==========================================
% Baseline
% ==========================================

\rowcolor{gray!30}
$\times$
& $\times$
& Pure CEM $300{\times}30$
& 76.00
& 77.33
& 79.67
& 100.00
& 83.25 \\

\midrule

% ==========================================
% Long-horizon prediction only
% ==========================================

$\checkmark$
& $\times$
& Pure CEM $300{\times}30$
& 87.00 (+11.00)
& 77.67 (+0.34)
& 82.67 (+3.00)
& 100.00 (0.00)
& 86.83 (+3.58) \\

\midrule

% ==========================================
% Long-horizon action only
% ==========================================

\multirow{5}{*}{$\times$}
& \multirow{5}{*}{$\checkmark$}
& Single-Pass
& 89.67 (+13.67)
& 100.00 (+22.67)
& 92.33 (+12.66)
& 99.00 (-1.00)
& 95.25 (+12.00) \\

& & Pure CEM $300{\times}30$
& 83.00 (+7.00)
& 76.70 (-0.63)
& 88.00 (+8.33)
& 100.00 (0.00)
& 86.92 (+3.67) \\

& & One-Step Refinement
& 93.00 (+17.00)
& 100.00 (+22.67)
& 99.00 (+19.33)
& 100.00 (0.00)
& 98.00 (+14.75) \\

& & Decoder-Guided CEM $16{\times}2$
& 92.00 (+16.00)
& 100.00 (+22.67)
& 93.33 (+13.66)
& 99.00 (-1.00)
& 96.08 (+12.83) \\

& & TTR
& 92.67 (+16.67)
& 100.00 (+22.67)
& 94.33 (+14.66)
& 99.00 (-1.00)
& 96.50 (+13.25) \\

\midrule

% ==========================================
% Both long-horizon objectives
% ==========================================

\multirow{5}{*}{$\checkmark$}
& \multirow{5}{*}{$\checkmark$}
& Single-Pass
& 92.33 (+16.33)
& 100.00 (+22.67)
& 80.00 (+0.33)
& 100.00 (0.00)
& 93.08 (+9.83) \\

& & Pure CEM $300{\times}30$
& 94.00 (+18.00)
& 80.67 (+3.34)
& 86.00 (+6.33)
& 100.00 (0.00)
& 90.17 (+6.92) \\

& & One-Step Refinement
& 95.00 (+19.00)
& 100.00 (+22.67)
& 99.67 (+20.00)
& 100.00 (0.00)
& 98.67 (+15.42) \\

& & Decoder-Guided CEM $16{\times}2$
& 94.33 (+18.33)
& 100.00 (+22.67)
& 90.67 (+11.00)
& 100.00 (0.00)
& 96.25 (+13.00) \\

% ==========================================
% Final row: Bold
% ==========================================

& & \textbf{TTR}
& \textbf{96.00 (+20.00)}
& \textbf{100.00 (+22.67)}
& \textbf{99.67 (+20.00)}
& \textbf{100.00 (0.00)}
& \textbf{98.92 (+15.67)} \\
\bottomrule
\end{tabular}
\end{adjustbox}
\end{table}

\begin{table}[!htbp]
\centering
\caption{Goal-reaching success rates (\%) on 25-step
goals under different training objectives. The ID-only and joint
FD + ID models both use TTR. Results are reported as mean $\pm$
standard deviation. Macro is the unweighted average across the
four tasks, with its standard deviation estimated assuming
independence across tasks. Bold indicates the best result
in each column.}
\label{tab:fd_id_ablation}
\small
\color{black}
\setlength{\tabcolsep}{5pt}
\renewcommand{\arraystretch}{1.05}
\begin{adjustbox}{max width=0.95\linewidth,center}
\begin{tabular}{@{}lrrrrr@{}}
\toprule
\textbf{Training objective}
& \textbf{Push-T}
& \textbf{Cube}
& \textbf{Reacher}
& \textbf{Two-Room}
& \textbf{Macro} \\
\midrule
FD only
& $3.00 \pm 0.82$
& $47.00 \pm 2.45$
& $11.00 \pm 0.82$
& $32.00 \pm 3.27$
& $23.25 \pm 1.06$ \\
ID only (TTR)
& $92.33 \pm 2.16$
& $100.00 \pm 0.00$
& $97.33 \pm 0.47$
& $95.33 \pm 0.47$
& $96.25 \pm 0.56$ \\
FD + ID (TTR)
& $\mathbf{96.00 \pm 3.00}$
& $\mathbf{100.00 \pm 0.00}$
& $\mathbf{99.67 \pm 0.58}$
& $\mathbf{100.00 \pm 0.00}$
& $\mathbf{98.92 \pm 0.76}$ \\
\bottomrule
\end{tabular}
\end{adjustbox}
\end{table}

\begin{figure}[!tb]
    \centering
    \includegraphics[width=0.95\linewidth,height=0.22\textheight,keepaspectratio]{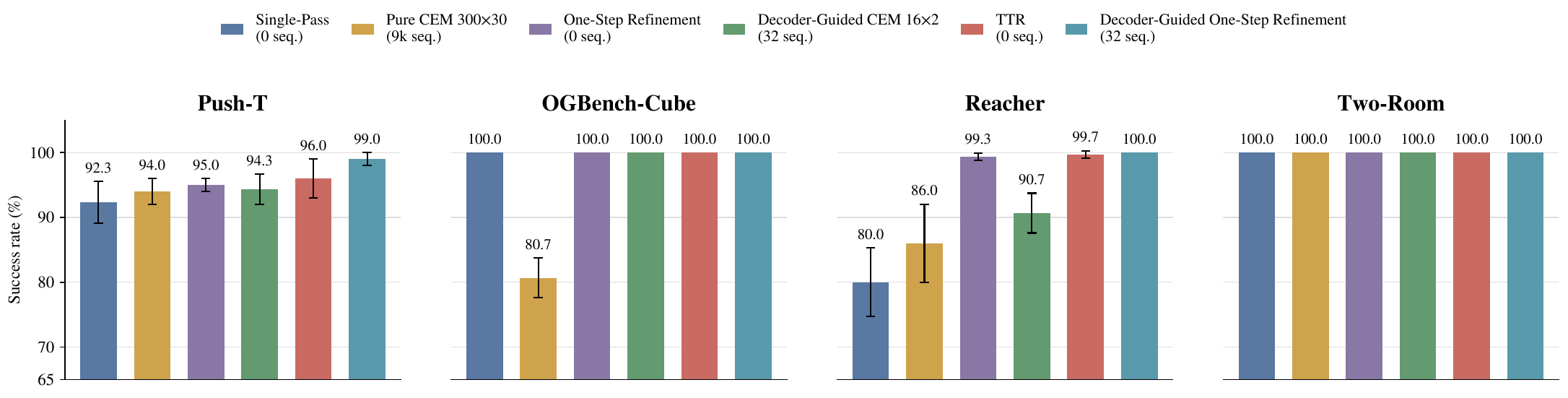}
    \caption{Comparison of different inference strategies on Push-T, OGBench-Cube,
    Reacher, and Two-Room environments.}
    \label{fig:inference_strategies}
\end{figure}

% Insert after the existing ablation on long-term forward and inverse objectives.

\begin{figure}[!tb]
    \centering
    \includegraphics[width=0.95\linewidth]
    {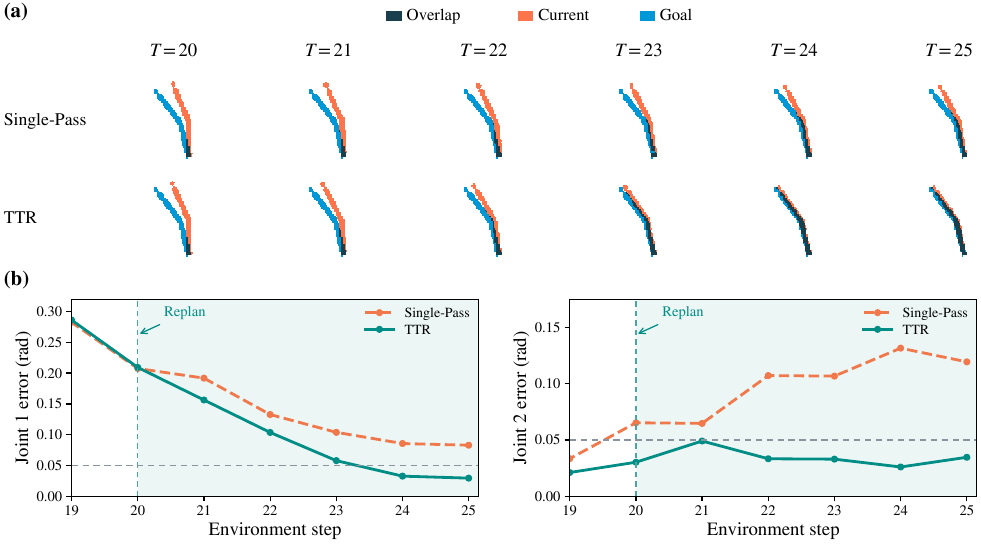}
    \caption{
    Effectiveness of TTR on the Reacher environment.
    (a) Goal alignment of Single-Pass and TTR
    from environment steps 20 to 25.
    (b) Joint errors during execution.
    The vertical dashed line marks replanning
    at step 20, and the horizontal dashed
    lines indicate the 0.05 rad threshold.
    }
    \label{fig:ttr_ablation}
\end{figure}

\paragraph{Control success.}
As shown in \LSFigRef{fig:inference_strategies},
Single-Pass reaches $93.08\%$ macro success without sampling,
exceeding Pure CEM's $90.17\%$ with $9$k sequences.
Decoder-Guided CEM reaches $96.25\%$ with $32$ samples;
TTR reaches $98.92\%$ without sampling.
Single-Pass already saturates on Cube and Two-Room.
TTR improves Reacher from $80.00\%$ to $99.67\%$ and
Push-T from $92.33\%$ to $96.00\%$, where open-loop
control remains imperfect.

\paragraph{Effectiveness of test-time replanning.}
As reported in \LSTabRef{tab:main_comparison}, TTR raises success
from $80.00\%$ to $99.67\%$ with the same Reacher model.
\LSFigRef{fig:ttr_ablation} illustrates how replanning at step 20
improves alignment and reduces final joint errors without
candidate sampling.

\begin{table}[!htbp]
\centering
\caption{Goal-reaching success rates (\%) on 50-step
goals. Values are means $\pm$ sample standard deviations over three
seeds. For each seed, Macro is the unweighted mean across the four
tasks. Parentheses give the gain over LeWM in percentage points,
computed before rounding.}
\label{tab:goal_offset_mismatch}

\small
\color{black}
\setlength{\tabcolsep}{4pt}
\renewcommand{\arraystretch}{1.7}
\begin{adjustbox}{max width=0.95\linewidth,center}
\begin{tabular}{@{}lrrrrr@{}}
\toprule
\textbf{Method} & \textbf{Push-T} & \textbf{Cube}
& \textbf{Reacher} & \textbf{Two-Room} & \textbf{Macro} \\
\midrule

\multicolumn{6}{@{}l}{\textit{Pure CEM ($300{\times}30$)}} \\
LeWM
& $36.00\!\pm\!5.57$ & $48.33\!\pm\!3.51$
& $89.67\!\pm\!1.53$ & $63.33\!\pm\!8.33$
& $59.33\!\pm\!4.19$ \\
LS-JEPA
& $\mathbf{52.00}\!\pm\!2.00$ (+16.00)
& $\mathbf{58.67}\!\pm\!3.06$ (+10.33)
& $\mathbf{92.67}\!\pm\!1.15$ (+3.00)
& $\mathbf{100.00}\!\pm\!0.00$ (+36.67)
& $\mathbf{75.83}\!\pm\!1.26$ (+16.50) \\
\midrule

\multicolumn{6}{@{}l}{\textit{LS-JEPA with TTR}} \\
25-step training horizon
& $21.33\!\pm\!1.15$ & $65.33\!\pm\!1.15$
& $\mathbf{99.67}\!\pm\!0.58$ & $96.00\!\pm\!0.00$
& $70.58\!\pm\!0.38$ \\
50-step training horizon
& $\mathbf{78.00}\!\pm\!1.73$ & $\mathbf{100.00}\!\pm\!0.00$
& $95.67\!\pm\!1.53$ & $\mathbf{100.00}\!\pm\!0.00$
& $\mathbf{93.42}\!\pm\!0.76$ \\
\bottomrule
\end{tabular}
\end{adjustbox}
\end{table}

\begin{figure*}[!htbp]
\centering
\includegraphics[width=0.98\textwidth,height=0.78\textheight,keepaspectratio]{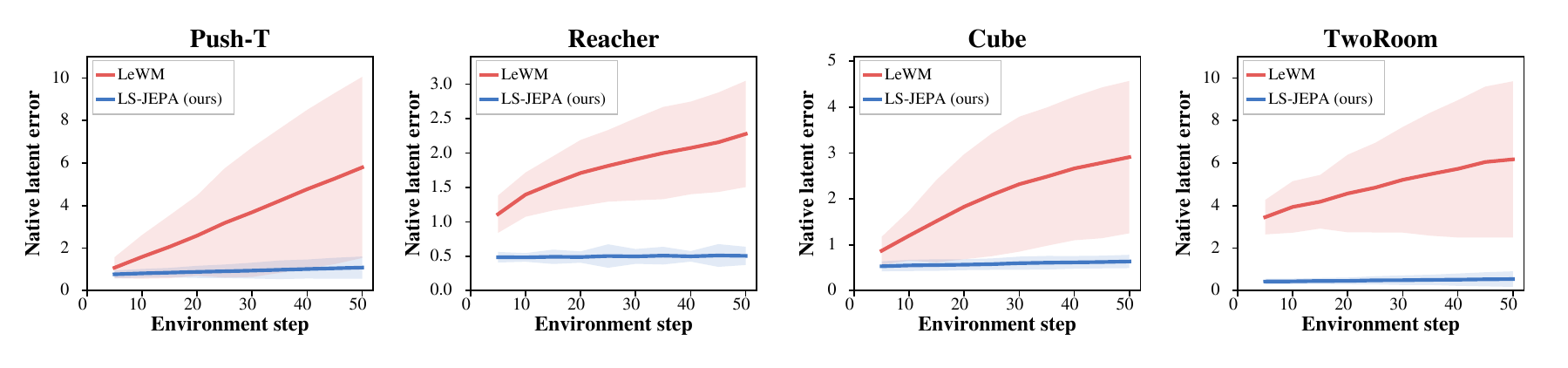}
\caption{Latent prediction errors of LS-JEPA and LeWM.
Both models roll out from matched contexts using identical recorded
actions, without observation updates.
Native errors compare predicted and encoded future states in each
model's latent space. One-step-normalized errors divide these errors
by the corresponding one-step error.
%Lower values indicate better prediction accuracy within each
%representation or slower relative error growth.
%Shading indicates uncertainty.
}
\label{fig:rollout_error_all}
\end{figure*}

\paragraph{Native latent drift.}
\label{sec:rollout_stability}
We compare LS-JEPA and LeWM in open-loop rollouts from matched
contexts using identical recorded actions.
\LSFigRef{fig:rollout_error_all} shows lower native latent error
and slower relative error growth for LS-JEPA.
Its one-step-normalized error is lower by $21.14\%$, $42.59\%$,
and $54.08\%$ at 10, 25, and 50 steps, respectively.
This comparison is representation-dependent, however;
variance-normalized MSE favors LeWM on Reacher,
as detailed in \LSAppRef{app:rollout_comparability}.

% Requires booktabs, multirow, adjustbox, and xcolor with table support.
\paragraph{Long-horizon planning and robustness.}
\label{sec:temporal_robustness}
To assess planning beyond the original 25-step training
horizon, we evaluate all methods on the same 50-step goals and report
results over three random seeds as shown in \LSTabRef{tab:goal_offset_mismatch}.
We first compare LeWM and LS-JEPA using the same Pure CEM planner
($300{\times}30$). Fixing the planner and its search budget allows us
to compare the learned world models under the same action-selection
procedure. LS-JEPA achieves higher success on all four tasks, with
macro success of $75.83\%$ versus $59.33\%$ for LeWM. 
We then test how the training horizon affects LS-JEPA with TTR while
keeping the evaluation goals fixed at 50 steps. With the original
training horizon of $T=5$ action blocks (25 steps), TTR achieves
$70.58\%$ macro success. Retraining LS-JEPA with $T=10$ blocks
(50 steps) raises macro success to $93.42\%$.

\par\medskip
\noindent
\begin{minipage}[c]{0.53\linewidth}
\paragraph{Prediction horizon.}
To test whether learning dynamics beyond a single transition improves
goal-reaching, we vary the training horizon $H$ on Push-T and evaluate
all models with the same Pure CEM planner.
As shown in \LSFigRef{fig:h_ablation_pusht}, success rises from
$69.33\!\pm\!6.35\%$ at $H=1$ to $88.3\%$ at $H=3$ and peaks at
$94.00\!\pm\!2.00\%$ at $H=5$. Thus, most of the improvement over
single-step training occurs within the first three steps, with a further
gain of about 5.7 percentage points from $H=3$ to $H=5$.
Beyond five steps, success falls to $87.00\!\pm\!4.00\%$ at $H=7$
and $77.67\!\pm\!2.52\%$ at $H=10$. Among the horizons tested,
$H=5$ therefore gives the best planning performance on Push-T.
\end{minipage}\hfill
\begin{minipage}[c]{0.44\linewidth}
    \centering
    \includegraphics[draft=false,
        width=0.95\linewidth,
        trim=0 18pt 0 0,
        clip
    ]{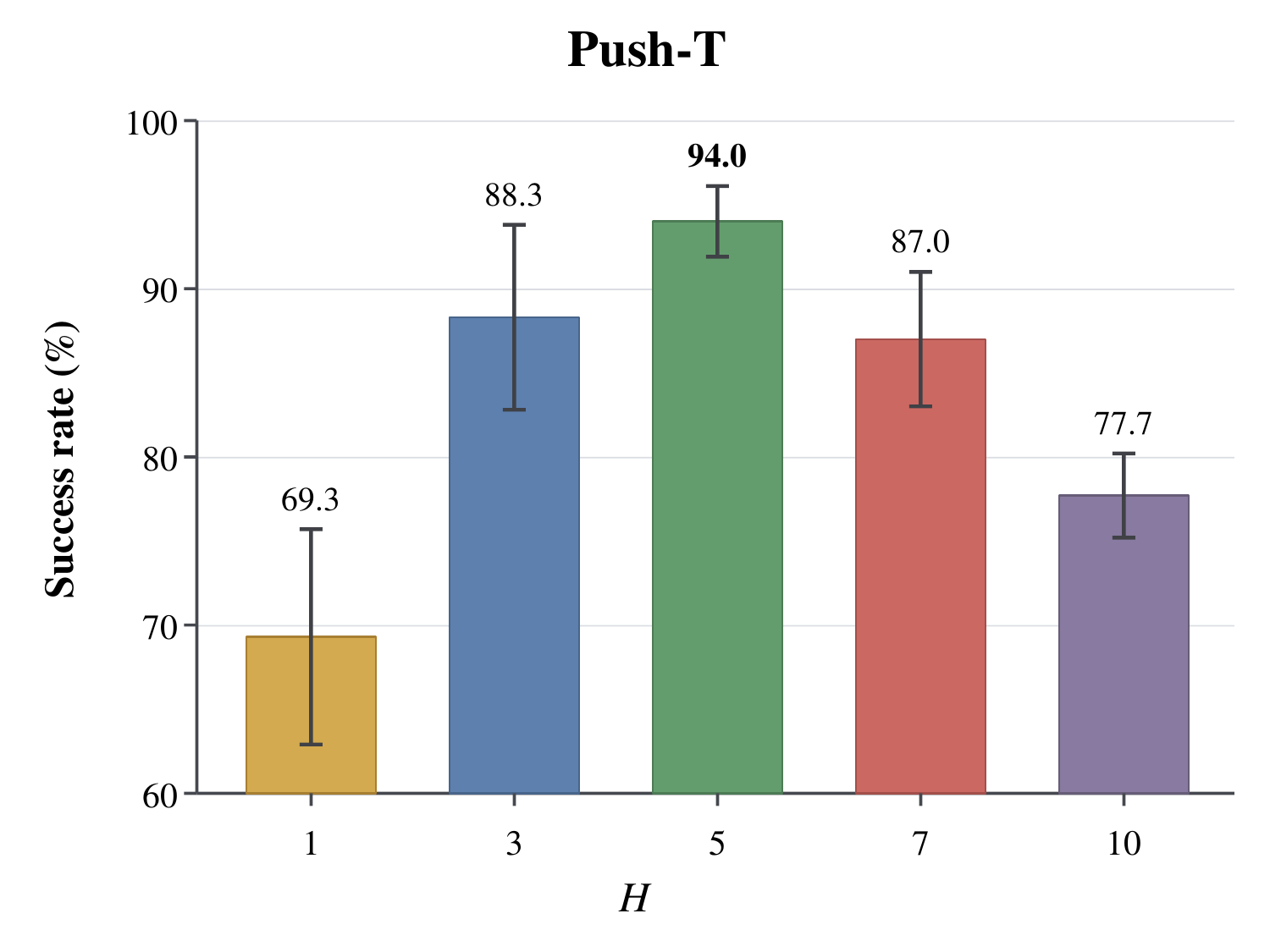}
    \captionof{figure}{Effect of prediction length $H$ on Push-T success.
    All models use the same Pure CEM planner.}
    \label{fig:h_ablation_pusht}
\end{minipage}
\par\medskip

\subsection{Generalization to LIBERO and LIBERO-Plus}

\begin{table}[!htbp]
\centering
\caption{Success rates (\%) on LIBERO. P.T.\ denotes embodied pretraining. Params is the inference-time parameter count; Latency is the per-action-chunk inference time (ms) reported by each paper (hardware not unified).}
\label{tab:libero_comparison}
\small
\color{black}
\setlength{\tabcolsep}{3pt}
\renewcommand{\arraystretch}{1.12}
\begin{tabular}{@{}w{c}{80pt}w{c}{20pt}w{c}{38pt}w{c}{40pt}w{c}{34pt}w{c}{34pt}w{c}{34pt}w{c}{34pt}w{c}{34pt}@{}}
\toprule
\textbf{Method} & \textbf{P.T.} & \textbf{Params} & \textbf{\makecell{Latency\\(ms)}}
& \textbf{Spatial} & \textbf{Object} & \textbf{Goal} & \textbf{Long} & \textbf{Avg.} \\
\midrule
$\pi$0.5 & \checkmark & 3.3B & 485 & 98.8 & 98.2 & 98.0 & 92.4 & 96.9 \\
LingBot-VA & \checkmark & $\sim$5B & -- & 98.5 & 99.6 & 97.2 & 98.5 & 98.5 \\
Motus & \checkmark & -- & -- & 96.8 & 99.8 & 96.6 & 97.6 & 97.7 \\
X-VLA & \checkmark & 0.9B & -- & 98.2 & 98.6 & 97.8 & 97.6 & 98.1 \\
VLA-JEPA & \checkmark & -- & -- & 96.2 & 99.6 & 97.2 & 95.8 & 97.2 \\
OpenVLA-OFT & \checkmark & 7B & 112 & 97.6 & 98.4 & 97.9 & 94.5 & 97.1 \\
UniVLA & \checkmark & $\sim$7B & -- & 96.5 & 96.8 & 95.6 & 92.0 & 95.2 \\
$\pi$0 & \checkmark & 3.3B & -- & 96.8 & 98.8 & 95.8 & 85.2 & 94.2 \\
SmolVLA & $\times$ & 0.45B & 245 & 90.0 & 96.0 & 92.0 & 71.0 & 87.3 \\
WorldVLA & \checkmark & 7B & -- & 87.6 & 96.2 & 83.4 & 60.0 & 81.8 \\
OpenVLA & \checkmark & 7B & 240 & 84.7 & 88.4 & 79.2 & 53.7 & 76.5 \\
Octo-Base & \checkmark & 93M & -- & 78.9 & 85.7 & 84.6 & 51.1 & 75.1 \\
Fast-WAM & $\times$ & 6B & 190 & 98.2 & 100.0 & 97.0 & 95.2 & 97.6 \\
Joint-WAM & $\times$ & 6B & -- & 99.6 & 99.4 & 98.2 & 96.8 & 98.5 \\
Faster-WAM & $\times$ & $\sim$5B & 66.5 & 99.6 & 99.8 & 98.2 & 98.2 & 99.0 \\
\midrule
\rowcolor{gray!12}
\textbf{LS-JEPA (Ours)} & \textbf{$\times$} & \textbf{0.03B} & \textbf{8.6}
& \textbf{99.6} & \textbf{98.2} & \textbf{97.4} & \textbf{97.0} & \textbf{98.05} \\
\bottomrule
\end{tabular}
\end{table}

\paragraph{Evaluation on LIBERO.}
To evaluate LS-JEPA on a broader set of manipulation
tasks, we report success rates on all 40 tasks in the four LIBERO
suites in \LSTabRef{tab:libero_comparison}. LS-JEPA achieves
an average success rate of $98.05\%$, with $99.6\%$ on Spatial,
$98.2\%$ on Object, $97.4\%$ on Goal, and $97.0\%$ on LIBERO-Long,
which requires the policy to complete longer action sequences.
With only 0.03B inference parameters, its diffusion-free policy
generates the entire action sequence in a single forward pass
in 8.6\,ms on an RTX~4090, substantially cheaper than the
strongest baselines. Additional transfer experiments evaluating our inverse dynamics
module on LeWAM~\citep{fu2026lewam} are reported in Appendix
\LSTabRef{tab:libero_lewam_transfer}.

\paragraph{Evaluation on LIBERO-Plus.}
To further assess generalization under distribution shift, we evaluate the
LIBERO-trained LS-JEPA model zero-shot on LIBERO-Plus, which introduces
seven types of perturbation (camera view, robot embodiment, language
instruction, lighting, background, visual noise, and layout). As reported in
\LSTabRef{tab:liberoplus_comparison}, LS-JEPA achieves an average success
rate of $76.13\%$, substantially outperforming strong world-action baselines
such as Fast-WAM ($49.1\%$), Joint-WAM ($66.3\%$), and Faster-WAM ($73.6\%$)
under the same zero-shot setting, while using only 0.03B inference parameters
and 8.6\,ms per action chunk. The largest gains appear on the language
($97.3\%$) and lighting ($88.1\%$) shifts, indicating that the
action-relevant latent representation transfers robustly beyond the training
distribution without any fine-tuning.

\begin{table}[!htbp]
\centering
\caption{Success rates (\%) on LIBERO-Plus across seven distribution shifts (zero-shot, trained on LIBERO). P.T.\ denotes embodied pretraining.}
\label{tab:liberoplus_comparison}
\small
\color{black}
\setlength{\tabcolsep}{3.5pt}
\renewcommand{\arraystretch}{1.05}
\begin{adjustbox}{max width=0.95\linewidth,center}
\begin{tabular}{@{}lccrcccccccr@{}}
\toprule
\textbf{Method} & \textbf{P.T.} & \textbf{Params} & \textbf{Latency (ms)}
& \textbf{Camera} & \textbf{Robot} & \textbf{Lang.} & \textbf{Light}
& \textbf{Backg.} & \textbf{Noise} & \textbf{Layout} & \textbf{Avg.} \\
\midrule
UniVLA & \checkmark & $\sim$7B & -- & 1.8 & 46.2 & 69.6 & 69.0 & 81.0 & 21.2 & 31.9 & 42.9 \\
OpenVLA-OFT & \checkmark & 7B & 112 & 56.4 & 31.9 & 79.5 & 88.7 & 93.3 & 75.8 & 74.2 & 69.6 \\
$\pi$0 & \checkmark & 3.3B & -- & 13.8 & 6.0 & 58.8 & 85.0 & 81.4 & 79.0 & 68.9 & 53.6 \\
$\pi$0-Fast & \checkmark & 3.3B & -- & 65.1 & 21.6 & 61.0 & 73.2 & 73.2 & 74.4 & 68.8 & 61.6 \\
WorldVLA & \checkmark & 7B & -- & 0.1 & 27.9 & 41.6 & 43.7 & 17.1 & 10.9 & 38.0 & 25.0 \\
OpenVLA & \checkmark & 7B & 240 & 0.8 & 3.5 & 23.0 & 8.1 & 34.8 & 15.2 & 28.5 & 15.6 \\
VLA-JEPA & \checkmark & -- & -- & 63.3 & 67.1 & 85.4 & 95.6 & 93.6 & 66.3 & 85.1 & 79.5 \\
$\pi$0.5 & \checkmark & 3.3B & 485 & 75.4 & 77.5 & 85.6 & 96.9 & 94.6 & 89.7 & 85.7 & 85.7 \\
Fast-WAM & $\times$ & 6B & 190 & 18.8 & 45.7 & 70.1 & 83.2 & 45.7 & 29.8 & 62.7 & 49.1 \\
Joint-WAM & $\times$ & 6B & -- & 37.5 & 64.5 & 93.0 & 95.0 & 55.9 & 47.3 & 79.6 & 66.3 \\
Faster-WAM & $\times$ & $\sim$5B & 66.5 & 53.8 & 71.6 & 94.7 & 96.3 & 61.3 & 63.6 & 79.1 & 73.6 \\
\midrule
\textbf{LS-JEPA (Ours)} & \textbf{$\times$} & \textbf{0.03B} & \textbf{8.6}
& \textbf{79.4} & \textbf{69.7} & \textbf{97.3} & \textbf{88.1} & \textbf{54.0} & \textbf{68.6} & \textbf{72.5} & \textbf{76.13} \\
\bottomrule
\end{tabular}
\end{adjustbox}
\end{table}

\section{Conclusion}
In this paper, we proposed LS-JEPA, which jointly learns forward and inverse dynamics at Long and Short-term temporal scales. We further proposed a TTR strategy for fast latent planning during inference time. The proposed approach achieved the state-of-the-art results of 96.00\%, 100.00\%, 99.67\%, and 100.00\% on Push-T, OGBench-Cube, Reacher, and Two-Room and a macro success of $98.92\%$ with $11$ ms per decision without candidate-sequence sampling. Beyond these low-dimensional control benchmarks, LS-JEPA further attains a $98.05\%$ average success rate across the four LIBERO manipulation suites with only 0.03B inference parameters and 8.6\,ms per action chunk, and a $76.13\%$ average success rate under the seven distribution shifts of LIBERO-Plus, demonstrating strong generalization with markedly reduced inference cost.

\paragraph{Limitation.}
LS-JEPA relies on forward and inverse dynamics objectives to organize the latent space, without an explicit distributional regularizer or direct supervision of task-relevant state variables. Incorporating latent regularization or auxiliary state-aware objectives might help improve representation coverage while preserving action sensitivity.

\section*{AI use statement}

In this work, we used generative AI tools to improve the clarity and readability of the manuscript, assist with literature retrieval and discovery, support algorithm implementation execution, and draft portions of the manuscript.
We have not used generative AI tools for generating synthetic datasets and proving mathematical claims.
We have reviewed all AI-assisted work. We examined the retrieved paper, verified the LLM-generated code by 2 of the authors and revised the generated content to achieve accurate illustration by all the authors. We take responsibility for the final content of this work, including text, claims, or artifacts produced with the aid of generative AI.

% \clearpage
\bibliographystyle{iclr2027_conference}
\bibliography{refs}

@inproceedings{hafner2019planet,
  title={Learning Latent Dynamics for Planning from Pixels},
  author={Hafner, Danijar and Lillicrap, Timothy and Fischer, Ian and Villegas, Ruben and Ha, David and Lee, Honglak and Davidson, James},
  booktitle={ICML},
  year={2019}
}

@inproceedings{hafner2020dreamer,
  title={Dream to Control: Learning Behaviors by Latent Imagination},
  author={Hafner, Danijar and Lillicrap, Timothy and Ba, Jimmy and Norouzi, Mohammad},
  booktitle={ICLR},
  year={2020}
}

@inproceedings{hansen2022tdmpc,
  title={Temporal Difference Learning for Model Predictive Control},
  author={Hansen, Nicklas and Wang, Xiaolong and Su, Hao},
  booktitle={ICML},
  year={2022}
}

@inproceedings{hansen2024tdmpc2,
  title={{TD-MPC2}: Scalable, Robust World Models for Continuous Control},
  author={Hansen, Nicklas and Su, Hao and Wang, Xiaolong},
  booktitle={ICLR},
  year={2024}
}

@inproceedings{zhou2025dinowm,
  title={{DINO-WM}: World Models on Pre-trained Visual Features enable Zero-shot Planning},
  author={Zhou, Gaoyue and Pan, Hengkai and LeCun, Yann and Pinto, Lerrel},
  booktitle={ICML},
  year={2025}
}

@article{maes2026lewm,
  title={{LeWorldModel}: Stable End-to-End Joint-Embedding Predictive Architecture from Pixels},
  author={Maes, Lucas and Le Lidec, Quentin and Scieur, Damien and LeCun, Yann and Balestriero, Randall},
  journal={arXiv:2603.19312},
  year={2026}
}

@article{zhang2026deltajepa,
  title={{Delta-JEPA}: Learning Action-Sensitive World Models via Latent Difference Decoding},
  author={Zhang, Zhenghao and Wang, Yuanxiang and Guan, Zhenyu and Yang, Yujia and Shi, Bingkang and Zong, Tianyu and Yi, Hongzhu and Chao, Guoqing and Chen, Xingchen and Yang, Tiankun and Bao, Chenxi and Yu, Tao and Zhou, Jingjing and Xu, Jungang},
  journal={arXiv:2606.31232},
  year={2026}
}

@article{ivashkov2026smwm,
  title={Sensorimotor World Models: Perception for Action via Inverse Dynamics},
  author={Ivashkov, Petr and Balestriero, Randall and Sch{\"o}lkopf, Bernhard},
  journal={arXiv:2606.20104},
  year={2026}
}

@article{yan2026psgjepa,
  title={Is Forward Prediction Enough? Physical State Grounding for {JEPA} World Models},
  author={Yan, Haodong and Zhu, Jiaguan and Jia, Mingyuan and Yin, Ruiqing and He, Junjie and Zhong, Zhide and Li, Junfeng and Lu, Jinxuan and Li, Hengtao and Zhang, Tianran and Chen, Jiayi and Song, Wenxuan and Chen, Wen and Gao, Yuxiang and Li, Haoang},
  journal={arXiv:2608.06799},
  year={2026}
}

@article{gan2026actswm,
  title={{ActSWM}: Action-Sensitive World Models for Long-Horizon Planning in Open-World Games},
  author={Gan, Zhenfeng and Zeng, ZiTong and Cheng, Jiajun and Song, Yeke and Tang, Yongyi and Wang, Xueqian},
  journal={arXiv:2607.26712},
  year={2026}
}

@inproceedings{pinneri2021icem,
  title={Sample-efficient Cross-Entropy Method for Real-time Planning},
  author={Pinneri, Cristina and Sawant, Shambhuraj and Blaes, Sebastian and Achterhold, Jan and Stueckler, Joerg and Rolinek, Michal and Martius, Georg},
  booktitle={CoRL},
  year={2021}
}

@article{zhang2026hwm,
  title={Hierarchical Planning with Latent World Models},
  author={Zhang, Wancong and Terver, Basile and Zholus, Artem and Chitnis, Soham and Sutaria, Harsh and Assran, Mido and Balestriero, Randall and Bar, Amir and Bardes, Adrien and LeCun, Yann and Ballas, Nicolas},
  journal={arXiv:2604.03208},
  year={2026}
}

@article{seo2026acid,
  title={{ACID}: Action Consistency via Inverse Dynamics for Planning with World Models},
  author={Seo, Gawon and Kim, Dongwon and Kwak, Suha},
  journal={arXiv:2607.02403},
  year={2026}
}

@article{nguyen2026latentgeometry,
  title={Latent Geometry Beyond Search: Amortizing Planning in World Models},
  author={Nguyen, Hoang and Xu, Xiaohao and Huang, Xiaonan},
  journal={arXiv:2605.08732},
  year={2026}
}

@inproceedings{sobal2025pldm,
  title={Learning from Reward-Free Offline Data: A Case for Planning with Latent Dynamics Models},
  author={Sobal, Vlad and Zhang, Wancong and Cho, Kyunghyun and Balestriero, Randall and Rudner, Tim G. J. and LeCun, Yann},
  booktitle={NeurIPS},
  year={2025}
}

@article{zhao2026subjepa,
  title={{Sub-JEPA}: Subspace {Gaussian} Regularization for Stable End-to-End World Models},
  author={Zhao, Kai and Nie, Dongliang and Lin, Yuchen and Luo, Zhehan and Gu, Yixiao and Fan, Deng-Ping and Zeng, Dan},
  journal={arXiv:2605.09241},
  year={2026}
}

@article{rubinstein1999cross,
  title={The Cross-Entropy Method for Combinatorial and Continuous Optimization},
  author={Rubinstein, Reuven Y.},
  journal={Methodology and Computing in Applied Probability},
  volume={1},
  number={2},
  pages={127--190},
  year={1999}
}

@article{ha2018worldmodels,
  title={World Models},
  author={Ha, David and Schmidhuber, J{\"u}rgen},
  journal={arXiv preprint arXiv:1803.10122},
  year={2018}
}

@article{hafner2023dreamerv3,
  title={Mastering Diverse Domains through World Models},
  author={Hafner, Danijar and Pasukonis, Jurgis and Ba, Jimmy and Lillicrap, Timothy},
  journal={arXiv preprint arXiv:2301.04104},
  year={2023}
}

@article{wu2022daydreamer,
  title={DayDreamer: World Models for Physical Robot Learning},
  author={Wu, Philipp and Escontrela, Alejandro and Hafner, Danijar and Goldberg, Ken and Abbeel, Pieter},
  journal={arXiv preprint arXiv:2206.14176},
  year={2022}
}

@article{assran2025vjepa2,
  title={{V-JEPA 2}: Self-Supervised Video Models Enable Understanding, Prediction and Planning},
  author={Assran, Mido and Bardes, Adrien and Fan, David and Garrido, Quentin and Howes, Russell and Komeili, Mojtaba and Muckley, Matthew and Rizvi, Ammar and Roberts, Claire and Sinha, Koustuv and Zholus, Artem and Arnaud, Sergio and Gejji, Abha and Martin, Ada and Hogan, Francois Robert and Dugas, Daniel and Bojanowski, Piotr and Khalidov, Vasil and Labatut, Patrick and Massa, Francisco and Szafraniec, Marc and Krishnakumar, Kapil and Li, Yong and Ma, Xiaodong and Chandar, Sarath and Meier, Franziska and LeCun, Yann and Rabbat, Michael and Ballas, Nicolas},
  journal={arXiv preprint arXiv:2506.09985},
  year={2025}
}

@inproceedings{wang2021cloud,
  title={{CLOUD}: Contrastive Learning of Unsupervised Dynamics},
  author={Wang, Jianren and Lu, Yujie and Zhao, Hang},
  booktitle={Conference on Robot Learning},
  year={2021}
}

@article{han2026wam,
  title={Enhancing Policy Learning with World-Action Model},
  author={Han, Yuci and Yilmaz, Alper},
  journal={arXiv preprint arXiv:2603.28955},
  year={2026}
}

@article{wang2026groupactions,
  title={World Models as Group Actions},
  author={Wang, Zijie and Zhang, Wei and Zhang, Weiming and Zhang, Fanqi and Tan, Xiao and Qin, Yipeng and Li, Guanbin},
  journal={arXiv preprint arXiv:2605.24578},
  year={2026}
}

@article{gao2026fastlewm,
  title={{Fast LeWorldModel}},
  author={Gao, Yuntian and Xu, Xiangyu},
  journal={arXiv preprint arXiv:2606.26217},
  year={2026}
}

@article{rakhimov2026qantara,
  title={{Qantara}: Bridge-Flow Training for Multi-Paradigm {JEPA} Control},
  author={Rakhimov, Ruslan and Bredis, George and Maksyuta, Yuriy and Gavrilov, Daniil},
  journal={arXiv preprint arXiv:2607.04978},
  year={2026}
}

@article{wang2026prism,
  title={{PRISM}: PRior-guided Imagination Sampling in world Models},
  author={Wang, Yuhai and Xia, Jiawei and Zhou, Rongxuan and Hu, Xiao and Shi, Yongliang and Du, Jing and Ye, Yang},
  journal={arXiv preprint arXiv:2606.07974},
  year={2026}
}

@article{nam2026cjepa,
  title={{Causal-JEPA}: Learning World Models through Object-Level Latent Interventions},
  author={Nam, Heejeong and Le Lidec, Quentin and Maes, Lucas and LeCun, Yann and Balestriero, Randall},
  journal={arXiv preprint arXiv:2602.11389},
  year={2026}
}

@article{sun2026intact,
  title={{INTACT}: Isomorphic Intent-to-Action Learning for Search-Free World Models},
  author={Sun, Junhan and Zhao, Hao and Zhang, Guofeng},
  journal={arXiv preprint arXiv:2607.26056},
  year={2026}
}

@article{bai2026tdjepa,
  title={{Temporal-Distance JEPA}: Plan-Aware Representation Learning for Latent World Model Predictive Control},
  author={Bai, Jiaxin and Xiong, Jiaxuan},
  journal={arXiv preprint arXiv:2607.25337},
  year={2026}
}

@misc{lecun2022path,
  title  = {A Path Towards Autonomous Machine Intelligence},
  author = {LeCun, Yann},
  year   = {2022},
  note   = {Position paper},
  url    = {https://openreview.net/forum?id=BZ5a1r-kVsf}
}

@article{fu2026lewam,
  author  = {Fu, Minghao and Siebert, Tavis and Halicki, Eryk and Balestriero, Randall},
  title   = {{LeWAM}: End-to-End World and Action Modeling with {JEPAs}},
  journal = {arXiv preprint arXiv:2610.12818},
  year    = {2026},
  url     = {https://arxiv.org/abs/2610.12818}
}

\appendix
\section{Supplementary Materials}
\label{sec:supplementary}

\subsection{Implementation and Reproducibility Details}
\label{app:implementation_details}

\paragraph{Training procedure.}
\LSAlgRef{alg:mjepa_training} gives the training procedure, including the temporary stop-gradient on the long-horizon inverse objective.
The schedule and numerical settings are specified below for all experiments.

\begin{algorithm} %[t]
\caption{\textbf{Progressive Training of LS-JEPA}}
\label{alg:mjepa_training}
\begin{algorithmic}[1]
\Require Trajectory window $(o_{t:t+H},a_{t:t+H-1})$, horizon $H$
\State Encode observations: $z_{t:t+H}\gets\Enc(o_{t:t+H})$
\State Predict $\hat z_{t+1}\gets\Pred(z_t,a_t)$ and compute $\mathcal{L}_{sp}$
\State Decode $\hat a_t\gets\Dec(z_{t+1}-z_t,1)$ and compute $\mathcal{L}_{sa}$
\State $\mathcal{L}\gets\lambda_{sp}\mathcal{L}_{sp}+\lambda_{sa}\mathcal{L}_{sa}$
\If{long-horizon objectives are active}
    \State Recursively roll out $\Pred$ for $H$ steps and compute $\mathcal{L}_{lp}$
    \State $d_{t,H}\gets z_{t+H}-z_t$
    \If{before full joint optimization}
        \State $\tilde d_{t,H}\gets\operatorname{sg}(d_{t,H})$
    \Else
        \State $\tilde d_{t,H}\gets d_{t,H}$
    \EndIf
    \State Decode $\hat{\mathbf a}_{t:t+H-1}\gets\Dec(\tilde d_{t,H},H)$ and compute $\mathcal{L}_{la}$
    \State $\mathcal{L}\gets\mathcal{L}
    +\lambda_{lp}\mathcal{L}_{lp}
    +\lambda_{la}\mathcal{L}_{la}$
\EndIf
\State Update $\Enc$, $\Pred$, and $\Dec$ by minimizing $\mathcal{L}$
\end{algorithmic}
\end{algorithm}

\paragraph{LSAD architecture.}
LSAD is a three-layer non-causal cross-attention Transformer shared across temporal scales.
Each MultiScaleDecoderBlock contains self-attention, cross-attention and a feed-forward module.
An MLP projects the 192-dimensional endpoint displacement $d_{t,k}$ into a 512-dimensional transition memory, which is combined with an embedding of horizon $k$.
Learnable action queries attend to this memory through eight heads, each with 64 dimensions.
The feed-forward width is 512, dropout is zero, and the maximum action horizon is five.
With action dimension 10, LSAD has 8,268,170 parameters ($\sim$8.27M); this count changes slightly with the task-specific action head.

We use the same decoder for $k=1$ and $k=H$, so both objectives train the shared inverse-dynamics model.
For fixed-horizon supervision, sliding windows provide endpoint transitions at different positions within each trajectory.

\paragraph{Progressive objective schedule.}
We start with local prediction and action recovery, then introduce the long-horizon objectives.
The loss weights $(\lambda_{\mathrm{sp}},\lambda_{\mathrm{sa}},\lambda_{\mathrm{lp}},\lambda_{\mathrm{la}})$ are $(1.0,10.0,0,0)$ in epoch 1 and $(1.0,10.0,0.5,1.0)$ in epoch 2.
During epoch 2, we detach the endpoint displacement passed to the long-horizon action decoder, blocking gradients from that loss to the encoder.
In epoch 3, we restore this gradient path and use weights $(1.0,10.0,1.0,1.0)$.
Epochs 4--10 use $(1.0,10.0,1.0,2.0)$, with the local objectives active throughout training.

\paragraph{Optimization and compute.}
We train a separate model from scratch for each environment.
The encoder is a ViT-Tiny/14 with a 192-dimensional representation, three context observations ($C=3$), and a default horizon of $H=5$.
Images are resized to $224\times224$ and normalized with ImageNet statistics.
All environments use frame skip five, so $H=5$ spans 25 simulator steps and matches the downstream goal interval.

The complete model has approximately 26.3M trainable parameters and is trained on a single NVIDIA RTX 4090 GPU.
We train for 10 epochs using AdamW, a learning rate of $10^{-4}$, weight decay of $10^{-3}$, and batch size 98 on every task.
We use BF16 mixed precision, gradient clipping at $1.0$, and linear learning-rate warmup followed by cosine decay.
An epoch takes approximately 1.8 hours on Push-T, OGBench-Cube and Reacher, and 0.7 hours on Two-Room.

\subsection{Alternative Inference Strategies}
\label{app:search_inference}

We describe three alternatives to Single-Pass decoding and TTR:
Pure CEM, One-Step Refinement, and Decoder-Guided CEM.
Given an initial observation $o_1$ and a goal observation $o_g$,
we define $z_1=\Enc(o_1)$ and $z_g=\Enc(o_g)$.
At the default horizon, a plan contains $H=5$ action blocks,
each spanning five environment steps.
Indices below refer to action blocks rather than individual
environment steps.

\paragraph{Pure CEM planning.}
CEM samples candidate action sequences $\mathbf a_{1:H}$
and evaluates them through recursive forward prediction,
starting from $\hat z_1=z_1$:
\begin{equation}
\hat z_{h+1}=\Pred(\hat z_h,a_h),
\qquad h=1,\ldots,H.
\end{equation}
Each sequence is scored by the discrepancy between its
predicted terminal state and the goal,
\begin{equation}
J(\mathbf a_{1:H})
=
d_z\!\left(\hat z_{H+1}(\mathbf a_{1:H}),z_g\right),
\end{equation}
where lower scores indicate closer predicted endpoints.
At each iteration, the lowest-scoring candidates are used
to update the sampling distribution.
We use 300 candidates per iteration and 30 iterations,
for a total of 9,000 candidate sequence evaluations.
Pure CEM uses the encoder and forward predictor without
calling LSAD.

\paragraph{One-Step Refinement.}
We first decode an initial plan
$\hat{\mathbf a}_{1:H}=\Dec(z_g-z_1,H)$.
Before each of the first $H-1$ blocks, we encode the current
observation and predict the next latent state under the
corresponding initial action.
LSAD then decodes the predicted displacement with horizon one,
and the resulting action block is executed.
For the final block, we decode directly from the observed
current-to-goal displacement.

\paragraph{Decoder-Guided CEM.}
We decode $\hat{\mathbf a}_{1:H}=\Dec(z_g-z_1,H)$
and execute its first $H-1$ blocks open-loop.
We then encode the new observation as $z_H=\Enc(o_H)$
and use CEM to optimize only the final action block:
\begin{equation}
J(a)=d_z\!\left(\Pred(z_H,a),z_g\right).
\end{equation}
The search uses 16 candidates per iteration over two iterations,
with optional initialization from the original final action
$\hat a_H$.
This requires 32 candidate block evaluations, each covering
the final five environment steps.
\LSAlgRef{alg:decoder_guided_cem} gives the procedure;
deployment results and planning costs are reported in
\LSSecRef{sec:inference_efficiency}.

\begin{algorithm}[t]
\caption{Decoder-Guided CEM}
\label{alg:decoder_guided_cem}
\begin{algorithmic}[1]
\Require Initial observation $o_1$, goal observation $o_g$,
horizon $H$
\State $z_1 \gets \Enc(o_1)$
\State $z_g \gets \Enc(o_g)$
\State $\hat{\mathbf a}_{1:H} \gets \Dec(z_g-z_1,H)$
\State Execute $\hat a_1,\ldots,\hat a_{H-1}$ open-loop
\State Observe $o_H$ and encode $z_H \gets \Enc(o_H)$
\State Initialize the CEM distribution,
optionally using $\hat a_H$
\For{$j=1,\ldots,2$}
    \State Sample 16 candidate action blocks
    \State Evaluate each candidate using
    $J(a)=d_z(\Pred(z_H,a),z_g)$
    \State Update the sampling distribution using
    the lowest-scoring candidates
\EndFor
\State Select the best candidate $a^*$
\State Execute the final action block $a^*$
\end{algorithmic}
\end{algorithm}

\subsection{Test-Time Replanning Procedure}
\label{app:ttr_algorithm}

TTR uses a fresh observation to replace the last block of the decoded plan.
With $H=5$, we execute the first four blocks, re-encode the observed state, and decode one final block towards the goal.
The procedure uses neither the forward predictor nor candidate search at inference, as detailed in \LSAlgRef{alg:ttr}.

\begin{algorithm}[t]
\caption{Test-Time Replanning}
\label{alg:ttr}
\begin{algorithmic}[1]
\Require Initial observation $o_1$, goal observation $o_g$, horizon $H$
\State $z_1 \gets \Enc(o_1)$
\State $z_g \gets \Enc(o_g)$
\State $\hat{\mathbf a}_{1:H} \gets \Dec(z_g-z_1,H)$
\State Execute $\hat a_1,\ldots,\hat a_{H-1}$ open-loop
\State Observe $o_H$ and encode $z_H \gets \Enc(o_H)$
\State $a_H^{\mathrm{exec}} \gets \Dec(z_g-z_H,1)$
\State Execute the corrected final action block $a_H^{\mathrm{exec}}$
\end{algorithmic}
\end{algorithm}

\subsection{Additional Rollout Diagnostics}
\label{app:method_diagnostics}

\LSFigRef{fig:rollout_error_all} includes Two-Room alongside the other three environments.
Under the same recorded actions, LS-JEPA has smaller prediction errors in its own latent space than LeWM has in its latent space.
\LSSecRef{sec:rollout_stability} discusses these results alongside the separate goal-offset planning experiment.
\LSAppRef{app:rollout_comparability} provides absolute statistics and examines how representation scale affects the comparison.

\subsection{Attention Rollout on Matched Observations}
\label{app:attention_rollout}

We use residual attention rollout to inspect which image regions receive attention in the learned encoders.
Both models receive identical frames, and we aggregate CLS-to-patch attention across all ViT layers.
Each map is normalized independently, so we compare spatial patterns rather than absolute attention values.

\begin{figure*}[!htbp]
    \centering
    \includegraphics[width=0.98\textwidth,height=0.78\textheight,keepaspectratio]{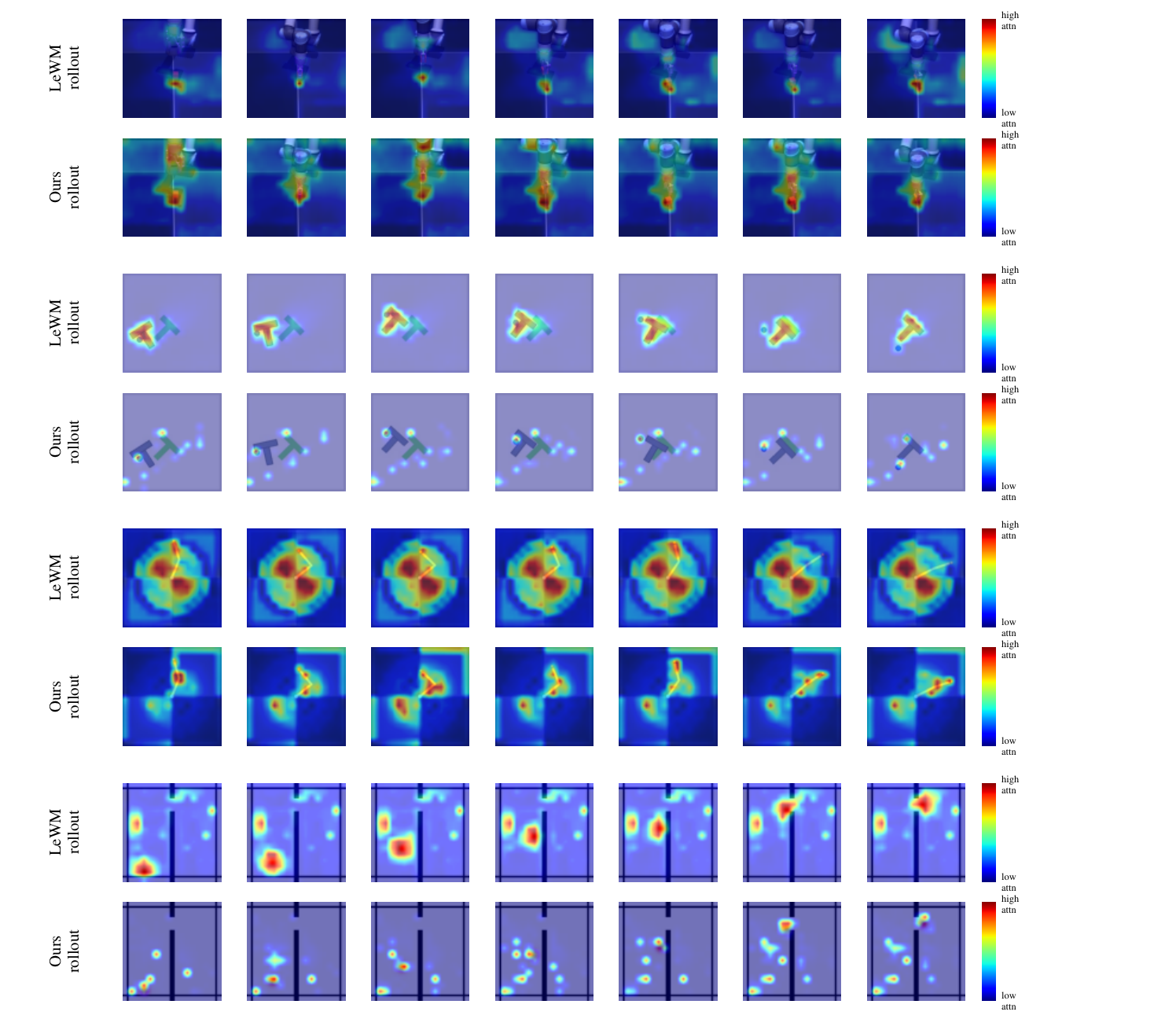}
    \caption{
\textbf{Attention rollout on matched frames.}
Rows show OGBench-Cube, Push-T, Reacher and Two-Room, with residual CLS-to-patch attention aggregated over all ViT layers for each model.
In the manipulation and articulated-control examples, LS-JEPA attends to contact regions and moving structures, while LeWM often highlights larger salient regions.
Each map is normalized independently, so colours can be compared spatially within a map but not in magnitude across maps.
}
    \label{fig:attention_rollout_combined}
\end{figure*}

On OGBench-Cube, LS-JEPA attention extends along the gripper--object interaction, while LeWM highlights more localized salient regions.
On Push-T, LeWM attends to much of the T-shaped object; LS-JEPA focuses more on the pusher and nearby contact regions.
Both encoders attend to the arm on Reacher, with LS-JEPA responses more concentrated along the links and near the end effector.
These examples suggest that LS-JEPA's attention is more closely associated with the parts involved in motion and contact.

The difference is less clear on Two-Room, where LS-JEPA attends to the agent and several separated regions of the scene.
Those responses alone do not reveal a route or a planned trajectory.
More generally, attention rollout cannot establish which visual features cause a control decision.
The patterns are compatible with learning to predict transitions and recover actions, but they do not explain the performance difference between the models.

\subsection{Matched Qualitative Control Trajectories}
\label{app:matched_trajectories}

We compare trajectories from identical start states to identical goals on Push-T, Reacher and Two-Room.
OGBench-Cube is shown in \LSFigRef{fig:sota_tradeoff}.
The three trajectories use expert actions, LeWM with Pure CEM $300{\times}30$, and LS-JEPA with TTR, respectively.
Red boxes mark LeWM frames after visible divergence; green boxes mark successful terminal states.

\begin{figure*}[!htbp]
    \centering
    \includegraphics[width=0.98\textwidth,height=0.78\textheight,keepaspectratio]{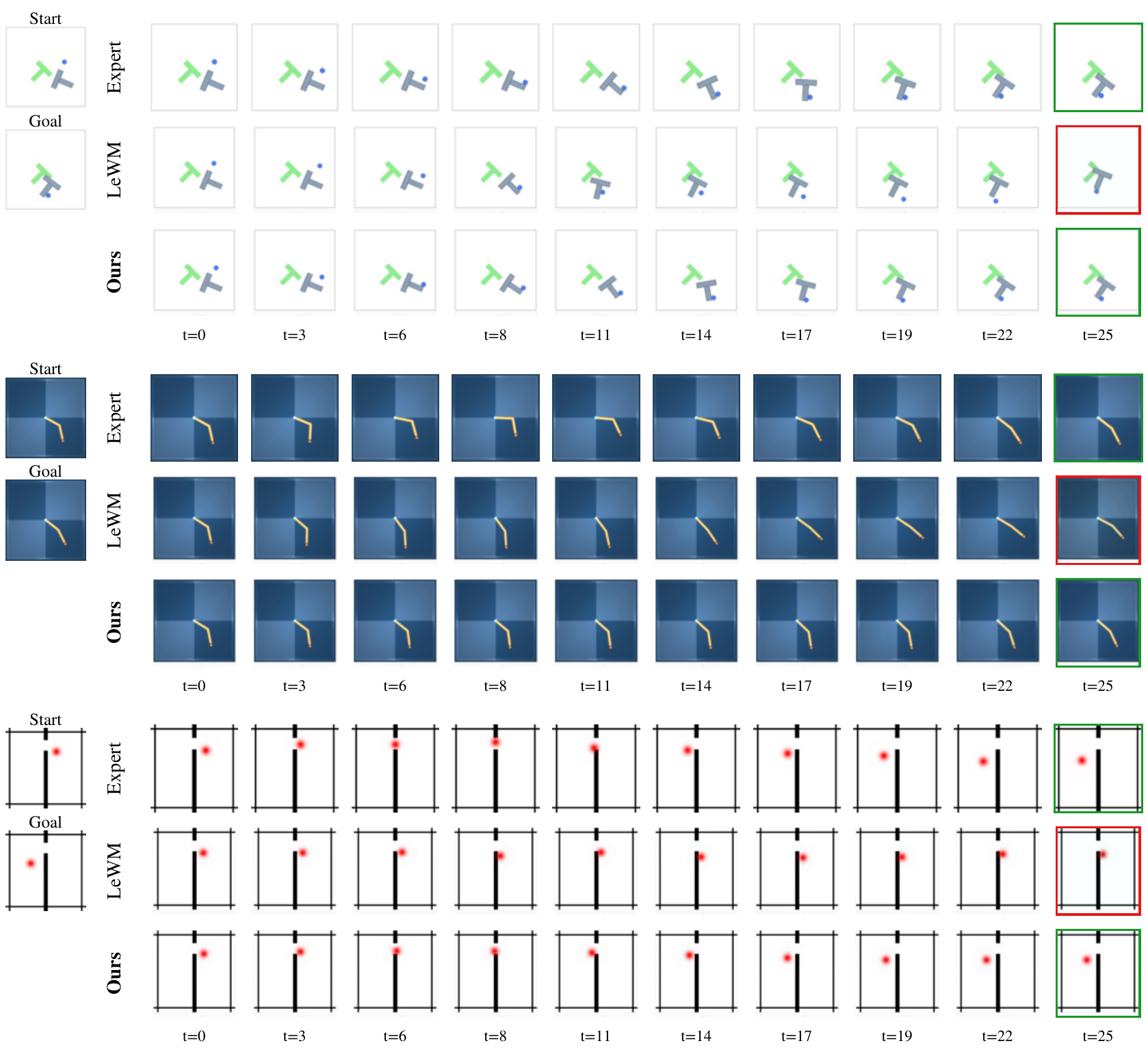}
    \caption{
\textbf{Matched control trajectories on Push-T, Reacher and Two-Room.}
The expert, LeWM with Pure CEM $300{\times}30$, and LS-JEPA with TTR share each start--goal pair and run for 25 simulator steps.
LeWM diverges late in these examples, while LS-JEPA reaches the goal.
Displayed trajectory times for LS-JEPA and LeWM are $0.5$\,s and $2.1$\,s on Push-T, respectively.
The corresponding times are $0.8$\,s and $2.9$\,s on Reacher, and $0.4$\,s and $2.1$\,s on Two-Room.
Red boxes mark LeWM frames after divergence; green boxes mark successful terminal states.
}
    \label{fig:matched_qualitative_trajectories}
\end{figure*}

In these examples, the methods remain close early in execution and separate later.
On Push-T, LeWM begins to deviate around $t=14$, after which the pusher and object no longer follow the expert progression.
LeWM gradually reaches an incorrect arm configuration on Reacher and departs from the successful path after the midpoint on Two-Room.
LS-JEPA with TTR stays closer to the expert progression and reaches the goal in all three examples.

CEM ranks action sequences using the learned predictor, so more samples need not resolve errors in that predictor.
Here, LeWM uses $9$k sampled sequences, whereas LS-JEPA uses a decoded plan and one feedback correction without candidate sampling.
These selected trajectories show how the methods can differ during execution; they neither identify the cause of failure nor estimate its frequency.
We assess performance across runs using the multi-seed success rates and report prediction errors separately.

\subsection{Additional Matched CEM Trajectories}
\label{app:additional_cem_cases}

\begin{figure*}[!htbp]
    \centering
    \includegraphics[width=0.98\textwidth,height=0.78\textheight,keepaspectratio]{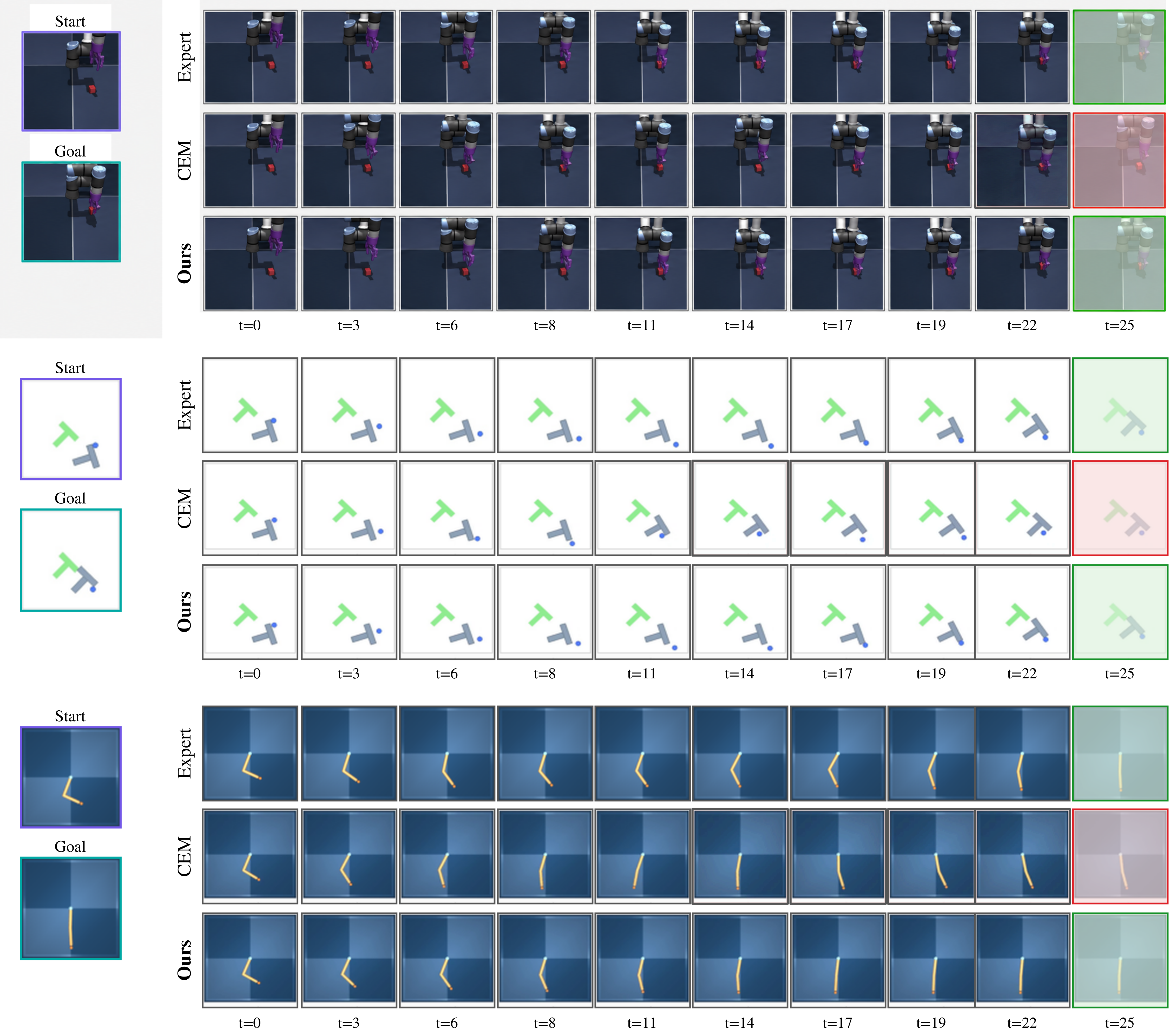}
    \caption{
\textbf{Further examples of late divergence under CEM.}
Rows show matched expert, CEM and LS-JEPA trajectories on OGBench-Cube, Push-T and Reacher.
Cube and Push-T span 25 simulator steps; Reacher spans 38.
The CEM trajectories initially approach the goal but depart later in execution.
Red boxes mark frames after divergence; green boxes mark successful expert and LS-JEPA terminal states.
}
    \label{fig:additional_cem_cases}
\end{figure*}

\LSFigRef{fig:additional_cem_cases} shows a second set of matched start--goal comparisons on OGBench-Cube, Push-T and Reacher.
The Cube and Push-T sequences span 25 simulator steps; the Reacher sequence extends to 38.

The CEM trajectories initially look plausible, with visible divergence around $t=22$--$25$ on Cube and $t=14$ on Push-T.
On Reacher, the discrepancy becomes visible around $t=21$ and persists through $t=38$.
LS-JEPA reaches the target in each of these examples, as do the expert trajectories.

The longer Reacher sequence makes the distinction between early progress and eventual success particularly clear.
An initially small discrepancy can persist through later decisions until the target is missed.
The frames cannot separate prediction error from search or execution error, so we use them to illustrate failure timing rather than diagnose its cause.

\subsection{Action-Conditioned Latent Transition Geometry}
\label{app:action_response_pca}

We examine how the latent response changes when we vary the action on Push-T.
The 17 categories comprise zero action and eight planar directions at magnitudes $0.5$ and $1.0$.
Both models use the same action labels, and their responses are projected onto two principal components.

\begin{figure*}[!htbp]
    \centering
    \includegraphics[width=0.98\textwidth,height=0.78\textheight,keepaspectratio]{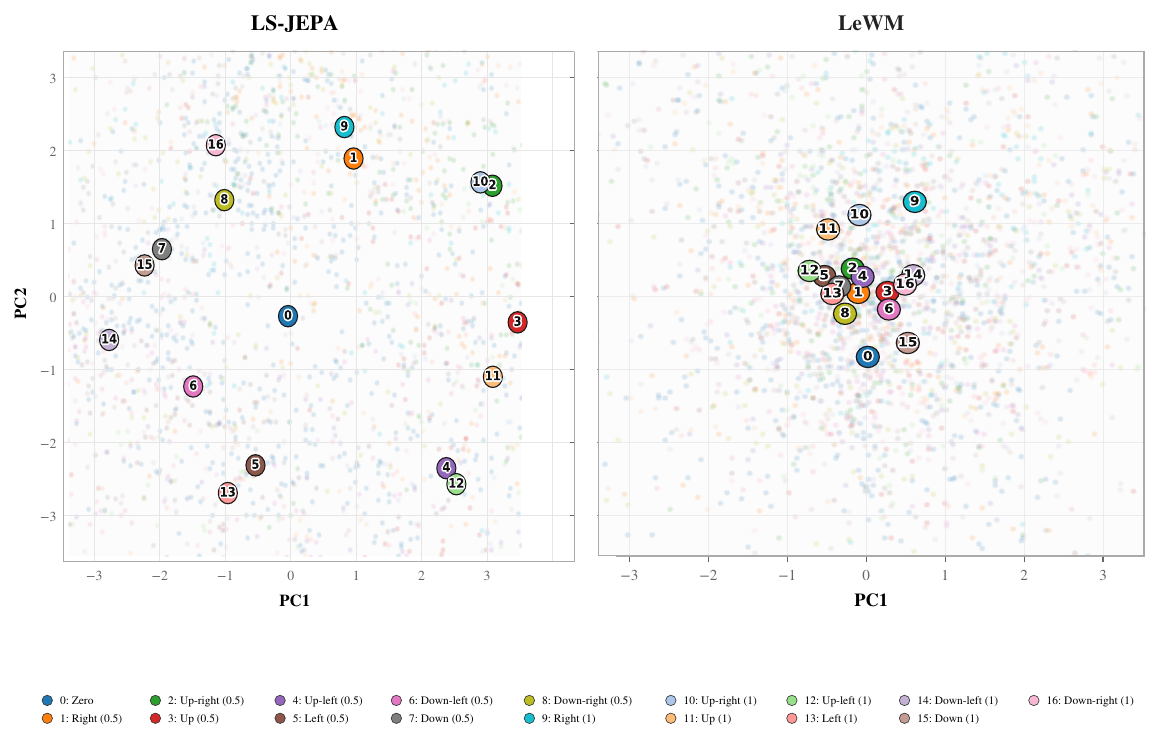}
    \caption{
\textbf{Action-conditioned latent responses on Push-T.}
Both models are evaluated with 17 action categories: zero action and eight planar directions at magnitudes $0.5$ and $1.0$.
Numbered markers identify categories; background points show the projected response distribution.
LS-JEPA responses are more separated in the displayed principal components, whereas LeWM responses overlap more near the centre.
The PCA axes do not define physical directions or calibrated distances.
}
    \label{fig:pusht_action_response_pca}
\end{figure*}

LS-JEPA's action representatives are more separated in the displayed projection, while LeWM's overlap more strongly near the centre.
Several direction--magnitude pairs occupy nearby but distinct regions, and the zero-action response is separated from many non-zero actions.
This is compatible with a displacement-based decoder: different actions need to produce distinguishable transitions for inverse recovery to be possible.

The projection does not test separability in the full representation or define physical action coordinates.

\subsection{Spectral Concentration of the Learned Representation}
\label{app:spectral_geometry}

\paragraph{Protocol.}
We examine whether variance is spread across the embedding or concentrated in a few directions.
For each task, we freeze the encoder and sample 2,000 offline windows, analysing both $z_t$ and $\Delta z=z_{t+H}-z_t$.
We summarize each covariance spectrum with its participation-ratio effective rank,
\begin{equation}
    r_{\mathrm{eff}}(\Sigma)
    =
    \frac{\left(\sum_i \lambda_i\right)^2}
         {\sum_i \lambda_i^2},
\end{equation}
where $\{\lambda_i\}$ are the covariance eigenvalues.
We also measure feature standard deviation, mean pairwise cosine similarity, dead dimensions and cumulative variance, and inspect low-dimensional projections.

\begin{table*}[t]
\centering
\caption{
\textbf{Effective rank and non-degeneracy diagnostics.}
LS-JEPA uses a 192-dimensional embedding and rank utilization is $r_{\mathrm{eff}}(z_t)/192$. Low effective rank indicates spectral concentration, while the feature-spread, cosine, and dead-dimension diagnostics test against trivial constant collapse.
}
\label{tab:spectral_geometry}
\scriptsize
\setlength{\tabcolsep}{3.0pt}
\renewcommand{\arraystretch}{1.05}
\begin{tabular}{lrrrrrrrr}
\toprule
& \multicolumn{2}{c}{$r_{\mathrm{eff}}(z_t)$}
& \multicolumn{2}{c}{$r_{\mathrm{eff}}(\Delta z)$}
& \multicolumn{4}{c}{LS-JEPA diagnostics} \\
\cmidrule(lr){2-3}\cmidrule(lr){4-5}\cmidrule(lr){6-9}
\textbf{Task}
& \textbf{LS-JEPA} & \textbf{LeWM}
& \textbf{LS-JEPA} & \textbf{LeWM}
& \makecell{\textbf{Rank}\\\textbf{util.}} & \makecell{\textbf{Feat.}\\\textbf{std}} & \makecell{\textbf{Mean}\\\textbf{cos.}} & \makecell{\textbf{Dead}\\\textbf{dims}} \\
\midrule
Push-T   & 4.85 & 85.67  & 7.52  & 74.43 & 2.5\% & 0.3699 & 0.068 & 0.0\% \\
Cube     & 4.98 & 100.25 & 7.72  & 75.05 & 2.6\% & 0.4614 & 0.049 & 0.0\% \\
Reacher  & 6.51 & 71.95  & 12.19 & 68.62 & 3.4\% & 0.1461 & 0.113 & 0.0\% \\
Two-Room & 2.60 & 79.53  & 3.54  & 81.97 & 1.4\% & 0.1692 & 0.060 & 0.0\% \\
\bottomrule
\end{tabular}
\end{table*}

\begin{figure}[!htbp]
    \centering
    \includegraphics[width=0.80\linewidth]{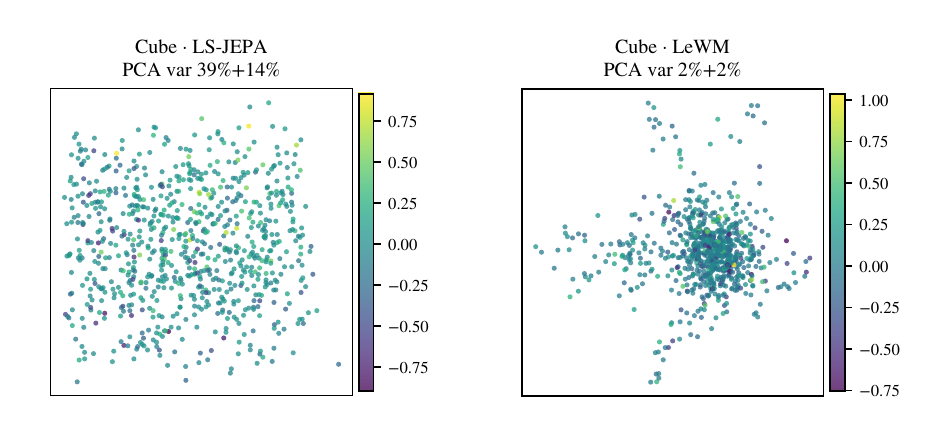}
    \caption{
\textbf{Leading principal components on OGBench-Cube.}
The first two components explain $39\%+14\%=53\%$ of LS-JEPA variance and $2\%+2\%=4\%$ of LeWM variance.
}
    \label{fig:cube_compact_geometry}
\end{figure}

\begin{figure*}[!htbp]
    \centering
    \includegraphics[width=0.98\textwidth,height=0.78\textheight,keepaspectratio]{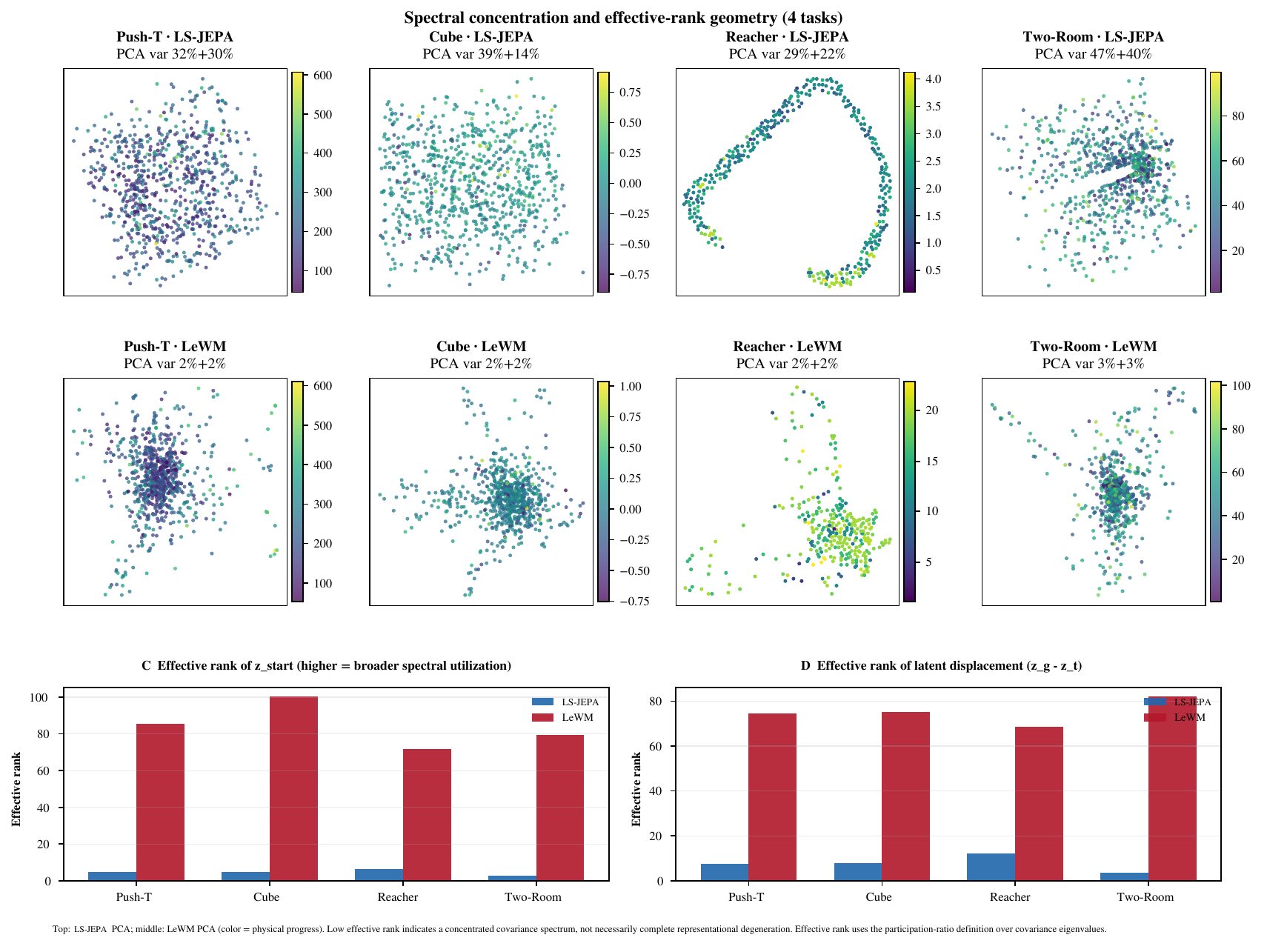}
    \caption{
\textbf{PCA projections and effective rank.}
LS-JEPA (top) and LeWM (middle) projections are coloured by physical progress.
The lower panels report effective ranks for states $z_t$ and endpoint displacements $\Delta z$.
LS-JEPA places more variance in its leading components than LeWM.
}
    \label{fig:spectral_rank_geometry}
\end{figure*}

\paragraph{A concentrated spectrum.}
LS-JEPA's state effective rank ranges from $2.60$ to $6.51$
in a 192-dimensional embedding, compared with $71.95$--$100.25$
for LeWM.
For endpoint displacements, the ranges are $3.54$--$12.19$
and $68.62$--$81.97$, respectively.
The leading two LS-JEPA components explain approximately
$62\%$, $53\%$, $51\%$ and $87\%$ of variance on Push-T,
Cube, Reacher and Two-Room.
The corresponding LeWM projections explain only about $4$--$6\%$.
The Cube example in \LSFigRef{fig:cube_compact_geometry} and
the cross-task projections in \LSFigRef{fig:spectral_rank_geometry}
show this concentration directly.

Low effective rank raises a reasonable concern about loss of information.
It does not, on its own, mean that the encoder maps every input to the same point.
Here, feature standard deviations remain non-zero, mean pairwise cosine similarities are low ($0.049$--$0.113$), and no dead dimensions are detected.
These checks rule against a trivial constant representation, while leaving open whether useful information has been lost in low-variance directions.

\paragraph{What low rank tells us about control.}
Effective rank measures how variance is distributed, not what that variance represents.
Cube is a useful example: LS-JEPA's displacement rank is $7.72$, compared with $75.05$ for LeWM, yet its action probe is better.
The probe rises from $R^2=0.105$ to $0.369$, and Direct and TTR both reach $100\%$ success.
PCA and UMAP make this structure visible but do not identify a unique physical coordinate system.

The other tasks show why rank alone is an incomplete diagnostic.
Push-T combines low rank with a positive action probe and success rates of $92.3\%$ for Direct and $96.0\%$ for TTR.
Reacher has feature standard deviation $0.1461$ and weak linear probing; Direct reaches $80\%$, but TTR raises success to $99.7\%$.
Two-Room has the lowest state effective rank and weak probing, yet Direct, Pure CEM and TTR all reach $100\%$.
The relation between the spectrum, action reconstruction and goal reaching differs across tasks.

\paragraph{Interpretation.}
We describe LS-JEPA's representation as spectrally concentrated and anisotropic.
LeWM's anti-collapse regularization favours broader spectral use, whereas LS-JEPA also trains endpoint displacements to recover actions while remaining predictive.
That combination may concentrate control-related variation in fewer directions, but the present diagnostics do not test this explanation directly.
They also do not establish low intrinsic dimensionality or show that every suppressed direction is irrelevant.
A more direct test would project onto the top-$k$ components and measure how control performance changes with $k$.

\subsection{Cross-Model Rollout Comparability}
\label{app:rollout_comparability}

\paragraph{Protocol and error measures.}
\label{sec:rollout_protocol}
We initialize both models from the same ground-truth context and roll them forward autoregressively under the recorded offline actions.
This measures recursive prediction without changes in action selection from closed-loop feedback.
\LSTabRef{tab:rollout_reduction} reports error reductions at matched environment steps using three normalizations.

Raw L2 measures each predictor's error in its own latent coordinates.
For temporal growth, we use $\tilde e_k=e_k/(e_1+\epsilon)$, which expresses later error relative to each model's one-step error.
Variance-normalized MSE instead divides per-dimension squared errors by ground-truth feature variance.
We use the one-step ratio as the primary comparison of error growth, while retaining the other two measures to expose their different behaviour.
None of these normalizations creates a shared physical-state metric across encoders.

\begin{table*}[t]
\centering
\caption{
\textbf{Reduction in rollout error relative to LeWM at matched environment steps.}
Positive values indicate lower error for LS-JEPA. Raw L2 is measured in each model's native latent space and is retained for its operational relevance to model-space prediction. Relative error normalizes by each model's one-step error, whereas Var.-norm. MSE divides per-dimension squared error by ground-truth feature variance, without one-step normalization. None of these metrics removes dependence on representation geometry.
}
\label{tab:rollout_reduction}
\scriptsize
\setlength{\tabcolsep}{5.0pt}
\renewcommand{\arraystretch}{1.05}
\begin{tabular}{llrrr}
\toprule
\textbf{Task} & \textbf{Metric} & \textbf{10 steps} & \textbf{25 steps} & \textbf{50 steps} \\
\midrule
\multirow{3}{*}{Push-T}
& Raw L2 & $+48.80\%$ & $+71.40\%$ & $+81.28\%$ \\
& Relative $e_k/e_1$ & $+28.22\%$ & $+59.91\%$ & $+73.76\%$ \\
& Var.-norm. MSE & $-32.01\%$ & $+62.69\%$ & $+81.22\%$ \\
\midrule
\multirow{3}{*}{Cube}
& Raw L2 & $+54.15\%$ & $+72.35\%$ & $+78.16\%$ \\
& Relative $e_k/e_1$ & $+24.96\%$ & $+54.75\%$ & $+64.26\%$ \\
& Var.-norm. MSE & $+31.57\%$ & $+78.77\%$ & $+85.84\%$ \\
\midrule
\multirow{3}{*}{Reacher}
& Raw L2 & $+65.38\%$ & $+72.27\%$ & $+77.82\%$ \\
& Relative $e_k/e_1$ & $+20.76\%$ & $+36.53\%$ & $+49.22\%$ \\
& Var.-norm. MSE & $-342.42\%$ & $-202.87\%$ & $-80.38\%$ \\
\midrule
\multirow{3}{*}{Two-Room}
& Raw L2 & $+88.92\%$ & $+89.99\%$ & $+91.21\%$ \\
& Relative $e_k/e_1$ & $+10.61\%$ & $+19.18\%$ & $+29.08\%$ \\
& Var.-norm. MSE & $+65.62\%$ & $+72.37\%$ & $+76.55\%$ \\
\bottomrule
\end{tabular}
\end{table*}

\paragraph{Absolute errors and representation scale.}
\LSTabRef{tab:rollout_absolute} gives the absolute quantities behind the normalized results in \LSSecRef{sec:rollout_stability}.
The feature variances differ substantially, especially on Reacher: $0.026$ for LS-JEPA and $0.987$ for LeWM.
Smaller raw distances can therefore reflect a smaller representation scale as well as prediction quality.
On Reacher, LS-JEPA has lower raw error and slower relative growth, but LeWM has lower variance-normalized MSE at all three reported horizons.
This disagreement limits what we can conclude from the raw rollout curves.

\begin{table*}[t]
\centering
\caption{
\textbf{Absolute open-loop rollout statistics.}
$e_k$ is raw Euclidean model-space error, $\tilde e_k=e_k/e_1$, and $e_k^{\mathrm{var}}$ is variance-normalized per-dimension MSE. With frame skip five, $k=5$ and $k=10$ correspond to 25 and 50 environment steps.
}
\label{tab:rollout_absolute}
\scriptsize
\setlength{\tabcolsep}{3.7pt}
\renewcommand{\arraystretch}{1.05}
\begin{adjustbox}{max width=0.98\textwidth,center}
\begin{tabular}{llrrrrrrrr}
\toprule
\textbf{Task} & \textbf{Model} & \textbf{Feat. var.} & $e_1$ & $e_{25}$ & $e_{50}$ &
$\tilde e_{25}$ & $\tilde e_{50}$ & $e_{25}^{\mathrm{var}}$ & $e_{50}^{\mathrm{var}}$ \\
\midrule
Push-T & LS-JEPA & 0.148 & 0.768 & 0.910 & 1.084 & 1.185 & 1.413 & 0.0326 & 0.0508 \\
       & LeWM   & 0.996 & 1.076 & 3.181 & 5.794 & 2.956 & 5.384 & 0.0874 & 0.2704 \\
\midrule
Cube   & LS-JEPA & 0.269 & 0.531 & 0.577 & 0.636 & 1.087 & 1.197 & 0.0068 & 0.0082 \\
       & LeWM   & 1.005 & 0.869 & 2.087 & 2.910 & 2.402 & 3.350 & 0.0318 & 0.0582 \\
\midrule
Reacher& LS-JEPA & 0.026 & 0.486 & 0.503 & 0.505 & 1.036 & 1.040 & 0.0569 & 0.0550 \\
       & LeWM   & 0.987 & 1.111 & 1.814 & 2.277 & 1.632 & 2.049 & 0.0188 & 0.0305 \\
\midrule
Two-Room & LS-JEPA & 0.034 & 0.428 & 0.485 & 0.542 & 1.133 & 1.267 & 0.0421 & 0.0660 \\
         & LeWM   & 0.954 & 3.454 & 4.844 & 6.172 & 1.402 & 1.787 & 0.1523 & 0.2816 \\
\bottomrule
\end{tabular}
\end{adjustbox}
\end{table*}

\paragraph{Attempted alignment to LeWM coordinates.}
We also tried evaluating LS-JEPA predictions after mapping them into the frozen LeWM space with a batch-fitted ridge regression.
This is a post-hoc alignment of separately learned embeddings, rather than an evaluation through a shared frozen encoder.
Mapped LS-JEPA errors were larger than LeWM's at every reported horizon.
At 10/25/50 environment steps, the reductions were $-276.94/-103.29/-38.19\%$ on Push-T and $-575.14/-294.38/-199.16\%$ on Cube.
They were $-457.58/-335.32/-270.21\%$ on Reacher and $-197.43/-132.54/-96.55\%$ on Two-Room.

The map already has a large reconstruction residual when applied to ground-truth embeddings, before any predicted rollout is introduced.
Mapped errors consequently combine prediction error with the error of the coordinate alignment.
We could not use this map to obtain a clean comparison of prediction quality.

The spectral differences in \LSAppRef{app:spectral_geometry} offer one possible explanation for the alignment difficulty.
LS-JEPA and LeWM have markedly different effective ranks and anisotropy, which a single fitted linear map must accommodate.
The failed alignment alone does not establish which differences cause the residual.

\paragraph{What the rollout comparison supports.}
Under recorded actions, LS-JEPA has less drift in its own latent space and slower error growth relative to its one-step error.
Variance normalization supports this comparison on some tasks but favours LeWM on Reacher.
We therefore do not interpret the rollout results as uniformly better physical-state prediction accuracy.
Whether the learned models support successful goal reaching is assessed separately in the closed-loop experiments.

% Insert at the end of the appendix, immediately before \end{document}.
% \subsection{Test-Time Replanning for 50-Step Goals}
% \label{app:ttr_50step}

% We evaluate two LS-JEPA models with TTR on the same
% 50-step goals. The first uses the original 25-step training horizon.
% We retrain the second with a 50-step horizon. As shown in
% Table~\ref{tab:ttr_50step_appendix}, retraining yields the largest gains
% on Push-T and Cube. Two-Room also improves, while Reacher success
% decreases by 4 percentage points.

% \begin{table}[!htbp]
% \centering
% \caption{TTR success rates (\%) on 50-step goals,
% averaged over three random seeds. The final column is the unweighted
% mean across the four tasks.}
% \label{tab:ttr_50step_appendix}
% \small
% \color{black}
% \setlength{\tabcolsep}{6pt}
% \renewcommand{\arraystretch}{1.05}
% \begin{adjustbox}{max width=0.95\linewidth,center}
% \begin{tabular}{lrrrrr}
% \toprule
% \textbf{Training horizon} & \textbf{Push-T} & \textbf{Cube}
% & \textbf{Reacher} & \textbf{Two-Room} & \textbf{Macro} \\
% \midrule
% 25 steps & 21.33 & 65.33 & \textbf{99.67} & 96.00 & 70.58 \\
% 50 steps (retrained)
% & \textbf{78.00} & \textbf{100.00} & 95.67
% & \textbf{100.00} & \textbf{93.42} \\
% \bottomrule
% \end{tabular}
% \end{adjustbox}
% \end{table}

% Appendix

\subsection{Transferability to LeWAM}
\label{appendix:lewam_transfer}

To further evaluate the transferability of our proposed inverse
dynamics module, we added our inverse dynamics module to LeWAM
and conducted additional experiments on the LIBERO benchmark.
As shown in Table~\ref{tab:libero_lewam_transfer}, adding our
inverse dynamics module consistently improves success rates
across all four task suites. Specifically, performance increases
by 6.30, 2.30, 3.00, and 7.80 percentage points on Spatial,
Object, Goal, and Long, respectively, resulting in an overall
improvement of 4.85 percentage points in mean success rate
(from 80.40\% to 85.25\%). These results demonstrate that
our inverse dynamics module can improve performance when
applied to another world model, supporting its transferability.

\begin{table}[!htbp]
\centering
\caption{
Transfer of our proposed inverse dynamics module to LeWAM
on the LIBERO benchmark. Success rates (\%) are reported
across four task suites. Mean is the unweighted average
across the four suites. 
}
\label{tab:libero_lewam_transfer}
\small
\color{black}
\setlength{\tabcolsep}{5pt}
\renewcommand{\arraystretch}{1.05}
\begin{adjustbox}{max width=0.95\linewidth,center}
\begin{tabular}{@{}lrrrrr@{}}
\toprule
\textbf{Method}
& \textbf{Spatial}
& \textbf{Object}
& \textbf{Goal}
& \textbf{Long}
& \textbf{Mean} \\
\midrule
LeWAM~\citep{fu2026lewam} (our evaluation)
& 78.20
& 81.80
& 88.00
& 73.60
& 80.40 \\
LeWAM + our inverse dynamics module
& \textbf{84.50} ($+6.30$)
& \textbf{84.10} ($+2.30$)
& \textbf{91.00} ($+3.00$)
& \textbf{81.40} ($+7.80$)
& \textbf{85.25} ($+4.85$) \\
\bottomrule
\end{tabular}
\end{adjustbox}
\end{table}

\subsection{Visual fidelity and future-prediction quality}
\label{app:pixelnew}

We train a pixel decoder on frozen CLS representations.
At each horizon, the decoder reconstructs the predicted latent
representation, and the resulting image is evaluated against
the corresponding observed frame using PSNR (dB).
Gap 50 denotes the difference between oracle reconstruction
PSNR and rollout prediction PSNR at environment step 50.
A smaller gap indicates that the rollout retains more of the
reconstruction quality available from the observed latent.

\begin{table}[htbp]
\centering
\color{black}
\small
\caption{
Pixel prediction quality at matched environment steps.
Pred. 5, Pred. 25, and Pred. 50 report rollout prediction
PSNR (dB) at the corresponding steps.
Gap 50 measures the oracle-to-rollout PSNR drop at step 50 (dB).
Higher prediction PSNR and lower Gap 50 indicate better performance.
Values in parentheses indicate the difference between LS-JEPA
and LeWM.
}
\label{tab:newprobe}
\setlength{\tabcolsep}{3pt}
\begin{adjustbox}{max width=0.95\linewidth}
\begin{tabular}{llrrrr}
\toprule
Task & Model & Pred. 5 $\uparrow$ & Pred. 25 $\uparrow$
& Pred. 50 $\uparrow$ & Gap 50 $\downarrow$ \\
\midrule
Two-Room & LeWM & 23.09 & 21.63 & 20.52 & 26.01 \\
Two-Room & LS-JEPA & 41.01 (+17.92) & 40.60 (+18.97)
& 39.07 (+18.55) & 5.51 (-20.50) \\
Push-T & LeWM & 31.01 & 27.88 & 25.23 & 7.16 \\
Push-T & LS-JEPA & 29.86 (-1.15) & 27.95 (+0.07)
& 25.72 (+0.49) & 5.51 (-1.65) \\
Cube & LeWM & 28.28 & 27.68 & 26.42 & 1.76 \\
Cube & LS-JEPA & 29.29 (+1.01) & 29.24 (+1.56)
& 28.76 (+2.34) & 0.28 (-1.48) \\
Reacher & LeWM & 38.72 & 34.34 & 32.14 & 9.39 \\
Reacher & LS-JEPA & 37.27 (-1.45) & 36.03 (+1.69)
& 34.67 (+2.53) & 5.94 (-3.45) \\
\bottomrule
\end{tabular}
\end{adjustbox}
\end{table}

At step 50, LS-JEPA achieves higher rollout PSNR and
smaller oracle-to-rollout gaps on all four tasks.
The largest rollout PSNR improvement occurs on Two-Room
(+18.55 dB), while the smallest occurs on Push-T
(+0.49 dB), as shown in \LSTabRef{tab:newprobe}.

\begin{figure}[!htbp]\centering
\includegraphics[width=0.88\linewidth,height=0.52\textheight,keepaspectratio]{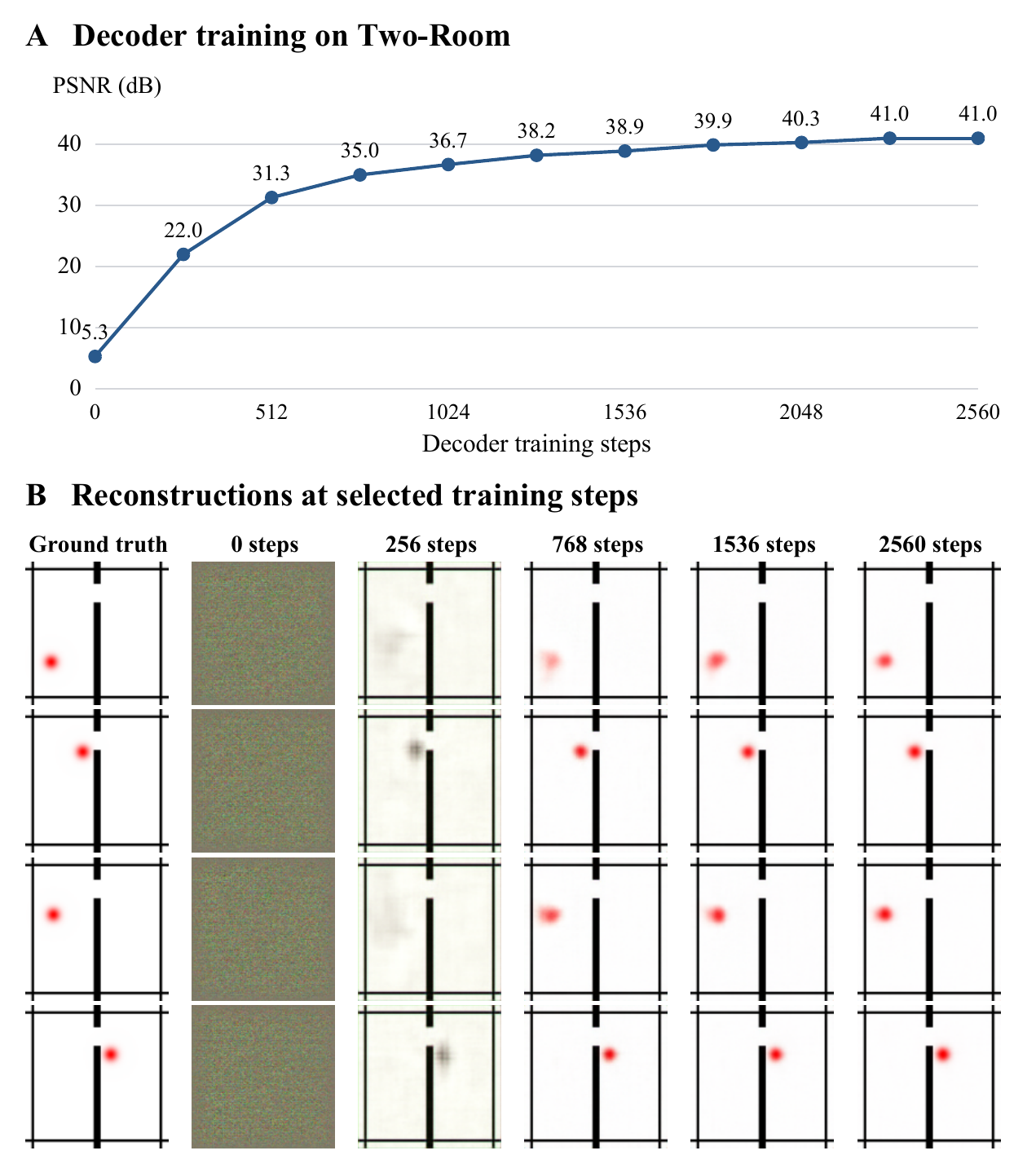}\par
\caption{Two-Room reconstruction during decoder training. With the encoder frozen, PSNR rises from 5.3 to 41.0 dB in 2,560 updates.}\end{figure}

\begin{figure}[!htbp]\centering
\includegraphics[width=0.95\linewidth,height=0.78\textheight,keepaspectratio]{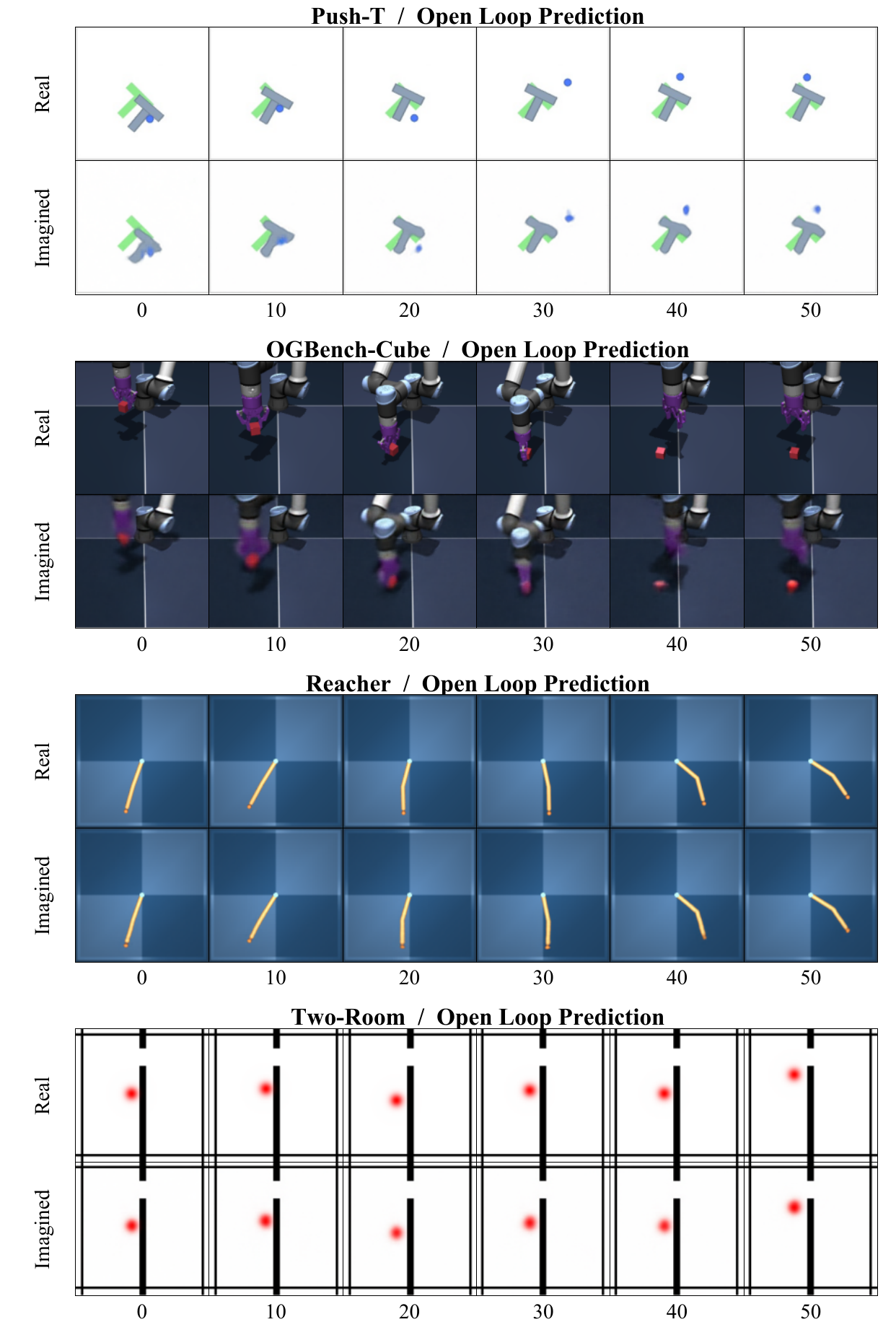}
\caption{Open-loop trajectories on Push-T, OGBench-Cube, Reacher and Two-Room. Columns show environment steps 0, 10, 20, 30, 40 and 50. The Cube rollout captures gripper motion but blurs the small object. Real and Imagined show observed and decoded open-loop frames at the same environment steps.}\end{figure}

\begin{figure}[!htbp]\centering
\includegraphics[width=0.95\linewidth,height=0.78\textheight,keepaspectratio]{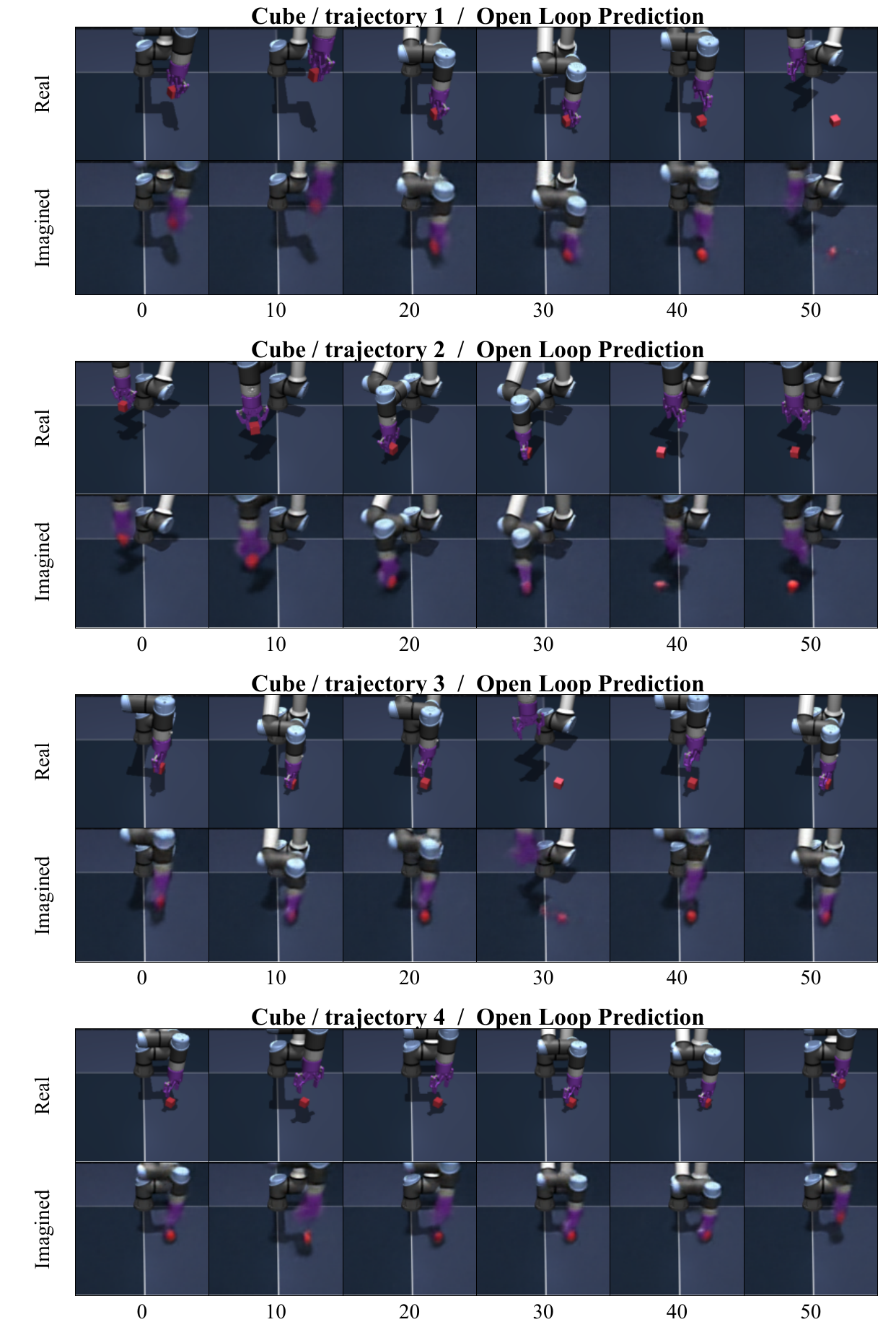}
\caption{Four Cube trajectories. Real and Imagined show observed and decoded open-loop frames at the same environment steps.}\end{figure}

\begin{figure}[!htbp]\centering
\includegraphics[width=0.95\linewidth,height=0.78\textheight,keepaspectratio]{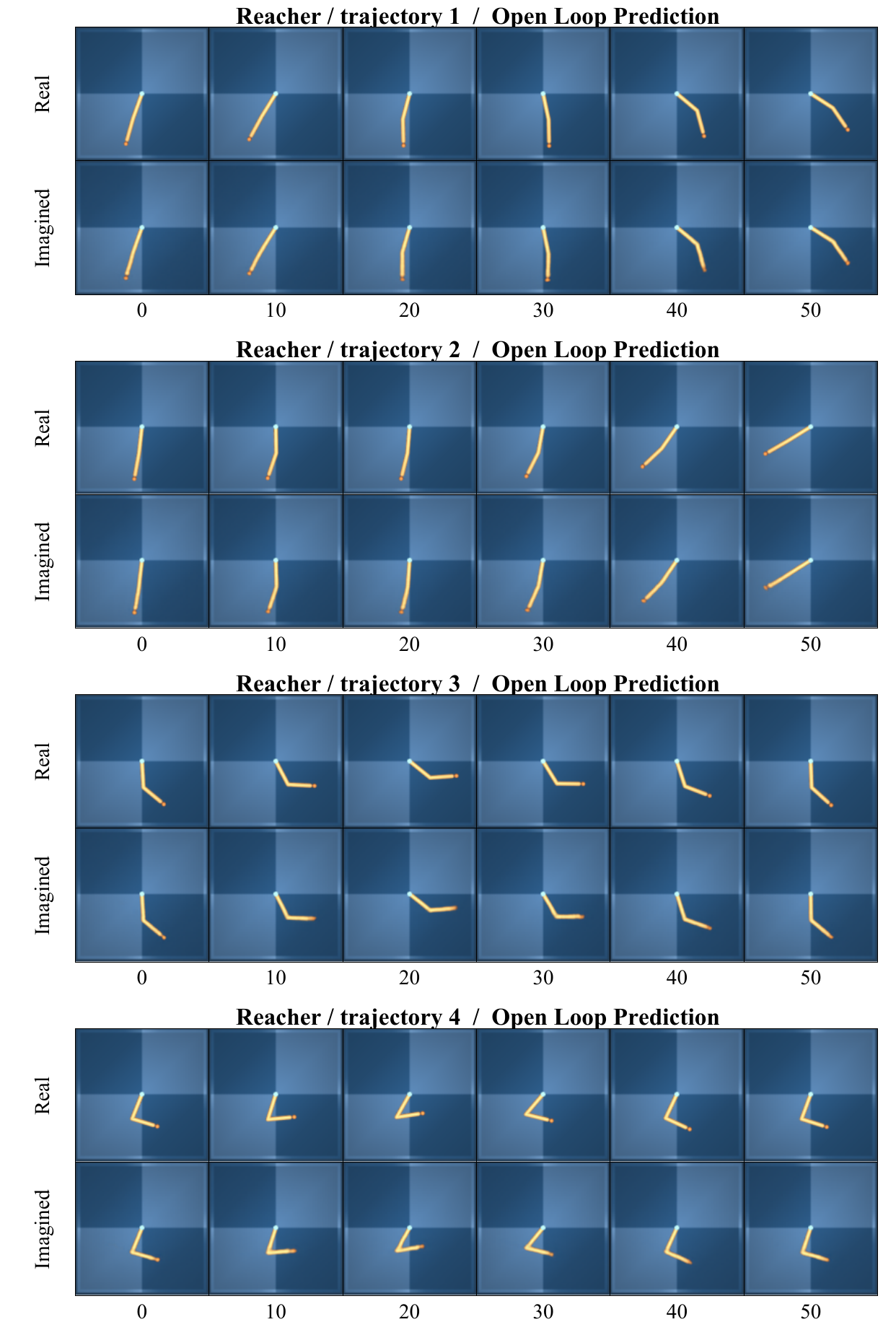}
\caption{Four Reacher trajectories. Real and Imagined show observed and decoded open-loop frames at the same environment steps.}\end{figure}

\end{document}